\documentclass[11pt]{article}
\IfFileExists{./arxiv_submission/trace_arxiv.tex}
  {\newcommand{\arxivpath}{arxiv_submission/}}
  {\newcommand{\arxivpath}{}}

\usepackage[utf8]{inputenc}	% Para caracteres en español
\usepackage{amsmath,amsthm,amsfonts,amssymb,amscd,bm}
\usepackage{multirow,booktabs}
\usepackage{xcolor}
\usepackage{fullpage}
\usepackage{lastpage}
\usepackage{enumitem}
\usepackage{fancyhdr}
\usepackage{mathrsfs}
\usepackage{mathabx}
\usepackage{wrapfig}
\usepackage{subcaption}
\usepackage{setspace}
\usepackage{calc}
\usepackage{multicol}
\usepackage{cancel}
\usepackage[retainorgcmds]{IEEEtrantools}
\usepackage[margin=3cm]{geometry}
\usepackage{amsmath}

\usepackage{empheq}
\usepackage{framed}
\usepackage[most]{tcolorbox}
\usepackage{xcolor}
\usepackage[english]{babel}

\usepackage{listings}
\usepackage{blindtext}
\usepackage[Symbol]{upgreek}

\usepackage{graphicx,array,makecell,needspace,float}
\usepackage{algorithm,algpseudocode}
\def\EE{\mathbb{E}}
\def\PP{\mathbb{P}}
\def\RR{\mathbb{R}}

\colorlet{shadecolor}{orange!15}
\newtheorem{theorem}{Theorem}

\newtheorem{assumption}{Assumption}

\usepackage{mathtools} % add text above / under arrows

\usepackage{natbib} % load before hyperref so citation links and labels resolve

\usepackage{xurl} % force linebreak in url

\usepackage[pdfusetitle]{hyperref}
\hypersetup{
    colorlinks=true,
    linkcolor=blue,
    filecolor=magenta,
    urlcolor=cyan,
    pdfpagemode=FullScreen,
}

\definecolor{codegreen}{rgb}{0,0.6,0}
\definecolor{codegray}{rgb}{0.5,0.5,0.5}
\definecolor{codepurple}{rgb}{0.58,0,0.82}
\definecolor{backcolour}{rgb}{0.95,0.95,0.92}

\lstdefinestyle{mystyle}{
  backgroundcolor=\color{backcolour}, commentstyle=\color{codegreen},
  keywordstyle=\color{magenta},
  numberstyle=\tiny\color{codegray},
  stringstyle=\color{codepurple},
  basicstyle=\ttfamily\footnotesize,
  breakatwhitespace=false,         
  breaklines=true,                 
  captionpos=b,                    
  keepspaces=true,                 
  numbers=left,                    
  numbersep=5pt,                  
  showspaces=false,                
  showstringspaces=false,
  showtabs=false,                  
  tabsize=2
}

\lstdefinestyle{promptstyle}{
  style=mystyle, columns=fullflexible, numbers=none,
  literate={–}{{--}}1 {—}{{---}}1 {−}{{$-$}}1 {→}{{$\rightarrow$}}1
           {≈}{{$\approx$}}1 {≥}{{$\geq$}}1
}
\newtcblisting{promptbox}[1]{
  breakable, title={#1}, width=\linewidth,
  colback=backcolour, colframe=black, colbacktitle=shadecolor, coltitle=black,
  boxrule=0.5pt, left=6pt, right=6pt, top=6pt, bottom=6pt,
  fonttitle=\bfseries, listing only, listing options={style=promptstyle}
}

\title{TRACE: Benchmarking Agentic Causal Estimation from Text under Covariate and Posterior Shift}
\author{%
  \begin{tabular}{@{}c@{\qquad}c@{\qquad}c@{}}
    Jianqing Fan\textsuperscript{1} & Ruirong Feng\textsuperscript{2} & Qishuo Yin\textsuperscript{1} \\
    \footnotesize\nolinkurl{jqfan@princeton.edu} &
    \footnotesize\nolinkurl{rf7382@princeton.edu} &
    \footnotesize\nolinkurl{qy1448@princeton.edu}
  \end{tabular}\\[1.25em]
  {\small\textsuperscript{1}Department of Operations Research and Financial Engineering, Princeton University}\\
  {\small\textsuperscript{2}Bendheim Center for Finance, Princeton University}
}
\hypersetup{pdfauthor={Jianqing Fan, Ruirong Feng, Qishuo Yin}}
\date{}

\begin{document}

\maketitle
\begingroup
\renewcommand{\thefootnote}{}
\makeatletter
\long\def\@makefntext#1{\noindent#1}
\makeatother
\footnotetext{This research is supported in part by the NSF grants \mbox{DMS-2053832}, \mbox{DMS-2210833}, and \mbox{DMS-2412029}, and the ONR grant \mbox{N00014-25-1-2317}.
The authors are listed in alphabetical order by surname.}
\endgroup

\begin{abstract}
Average treatment effect (ATE) estimation is central to causal inference, but extending it to settings with open-ended text covariates is not straightforward. An estimator must connect information in individual narratives to a target-population effect, even when source and target populations differ in their covariates and causal mechanisms. Large language models (LLMs) can interpret text and perform mathematical reasoning, but those abilities alone do not ensure reliable effect estimates. To study this gap, we introduce TRACE-Bench, an end-to-end benchmark built from social narratives for evaluating ATE estimation across shifted source and target domains. Generic LLM agents, including direct estimation and planning-based approaches, are unreliable on this benchmark, while structured statistical estimators remain competitive. We therefore propose TRACE, a shift-adaptive framework that retains transferable source information and adapts the mechanisms that change. TRACE-AGENT learns and adapts natural-language contexts for causal estimation before doubly robust aggregation. TRACE-NN is an LLM-free, factor-augmented neural realization of the same framework. Across foundation models, TRACE-AGENT consistently improves ATE estimation over generic agent baselines, while TRACE-NN remains competitive with substantially larger LLMs. We finally prove that the proposed TRACE is doubly robust, which will give consistent estimation of ATE as long as either the propensity or outcome model is consistently estimated. 
\end{abstract}

% !TEX root = ../main.tex
\section{Introduction}
Many questions in social science are recorded as narratives rather than rows in a table. Interviews, case reports, policy documents, and online discussions can describe who received an intervention, what happened afterward, and which treatment circumstances may have affected both. The scientific goal is often a population-level quantity such as the average treatment effect (ATE), instead of a prediction or judgment about one narrative. Estimating this quantity from text requires a model to recover confounding information across many accounts and use it in a valid causal estimator.

\begin{figure}[t]
\centering
\includegraphics[width=\textwidth]{\arxivpath 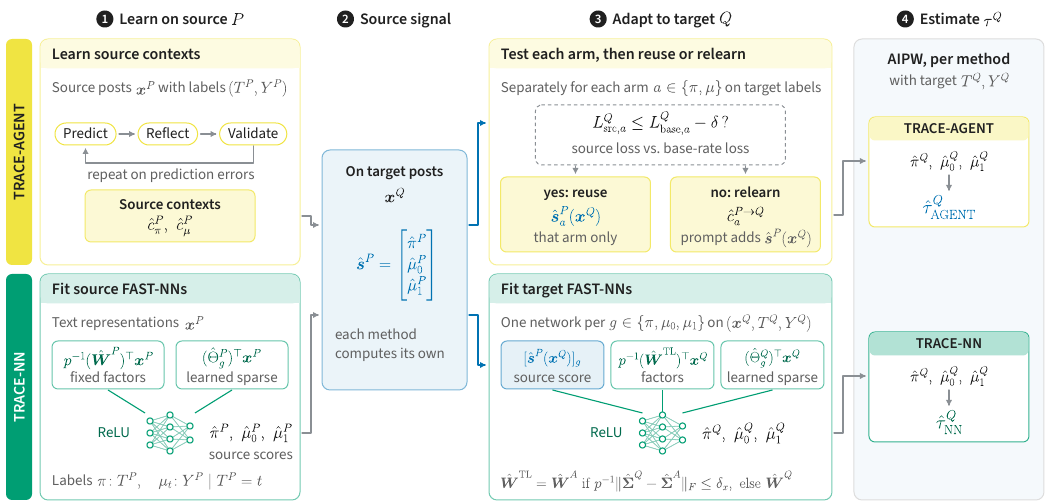}
\caption{Overview of TRACE-AGENT and TRACE-NN. The two methods share a four-stage pipeline consisting of source learning, shift diagnosis, target adaptation, and AIPW estimation of the target ATE. TRACE-AGENT learns LLM contexts, while TRACE-NN fits factor-augmented neural networks.}
\label{fig:transfer_pipeline}
\end{figure}

This problem becomes even more complicated when the population of interest has little labeled data. A related source population may be much larger, but it can be hard to make the assumption that the source narrative distribution is the same as the target population since they may cover different topics and their treatment and outcome mechanisms can differ. These changes create covariate shift and posterior shift. Pooling the two populations can then introduce bias, while estimating every target mechanism from the small target sample can have high variance. A useful transfer method must decide which source information still applies and which parts need to be relearned for the target population.

While the large language models (LLMs) offer a natural way to work with raw narratives \citep{dhawan2024end, guo2025aita, ma2026llm}, reading a narrative to estimate an ATE is a different task. Existing causal benchmarks mainly test verbal reasoning or tabular analysis \citep{jin2024corr2cause, liu2024qrdata, hu2024infiagent}; they do not measure whether a system can complete this statistical task from raw text under population shift. Nor do they reveal whether a general-purpose agent can execute the analysis reliably without being given a specialized causal pipeline.

We introduce \textbf{TRACE-Bench} to evaluate this capability. TRACE-Bench contains 21 source--target ATE estimation tasks built from 60,738 posts on Reddit's r/AmITheAsshole \citep{guo2025aita}, where users describe social dilemmas and discuss if there is a fault. Each unit is one post: the covariate $X$ is the post text before comment exposure; the treatment is exposure to the top-upvoted comment ($T=1$) or a randomly selected comment from the same thread ($T=0$); and the outcome is an LLM-generated moral verdict, coded as $Y=1$ for fault detected and $Y=0$ for no fault detected. For each post, an LLM judge provides the paired potential outcomes $Y(1)$ and $Y(0)$. The estimator observes only the outcome under one simulated treatment assignment, while the mean paired difference in the target population serves as the known ground-truth ATE. The benchmark does not prescribe an agent architecture, a text representation, or a causal estimator. A system is evaluated only by the accuracy of its target ATE estimates. On this benchmark, directly asking six LLMs to read the observed records and estimate the ATE gives RMSEs from 0.0387 to 0.3653. The compact neural estimator TRACE-NN obtains an RMSE of 0.0327, making even the best LLM under direct estimation 18\% worse. This result shows that general language ability alone does not solve the statistical problem. It also motivates a dedicated pipeline that lets an LLM read the text while controlling how its predictions enter the ATE estimator.

We propose \textbf{TRACE} (\textbf{T}ext \textbf{R}easoning and \textbf{A}daptive \textbf{C}ausal \textbf{E}stimation) to address the limitations of existing methods. TRACE has two implementations that follow the same four stages: learn source nuisance models, diagnose shift, adapt to the target population, and estimate the target ATE by augmented inverse propensity weighting \citep{bang2005doubly,farrell2015robust}. The source-to-target interface consists of three predictions: the propensity score and the two outcome regressions. \textbf{TRACE-AGENT} implements the four stages with a frozen LLM: it learns propensity and outcome contexts from source labels, tests their transferability on held-out target data, and reuses or adapts them before ATE estimation. This procedure works with different LLM backbones and, across all six tested models, outperforms generic agents and target-only context learning. \textbf{TRACE-NN} is a simplified, LLM-free realization of TRACE-AGENT. It replaces the LLM components with factor-augmented sparse neural networks \citep{fan2024factor,fan2025factor}, while retaining the same transfer interface and doubly robust estimator. TRACE-NN outperforms every generic LLM-agent configuration with approximately 100.46 million parameters, about $40\times$ fewer than the smallest LLM tested. During target adaptation, both realizations consume target data and source predictions rather than source records or source-model weights, and neither repeats source training. This interface keeps the source and target records separate and limits data movement. Under the conditions in Section~\ref{sec:theory}, the shared estimator is consistent when either both outcome models or the propensity model are consistently estimated, allowing the other component to be misspecified.

Our contributions can be summarized as follows:
\begin{itemize}
    \item \textbf{Benchmark.} We introduce TRACE-Bench, 21 tasks for evaluating target ATE estimation from raw narratives under covariate and posterior shift. Its paired outcomes provide numerical ground truth without imposing an agent architecture or estimation procedure. We also find the limitations of existing LLMs on this task as demonstrated by our experiments.

    \item \textbf{Method and package.} We develop TRACE, a four-stage pipeline that learns source nuisance models, diagnoses shift, adapts the mechanisms that change, and applies doubly robust aggregation. The package includes TRACE-AGENT for different LLM backbones and TRACE-NN as its lighter neural case. Both transfer source predictions without requiring source records, weights, or source retraining at the target site. Our methods significantly improved the capacity of LLMs to accomplish the task as verified by experiments on multiple different models.

    \item \textbf{Statistical grounding.} We establish double robustness of the shared AIPW estimator: under the stated identification, moment, clipping, and nuisance-convergence conditions, consistent estimation of either both outcome models or the propensity model suffices for consistent target ATE estimation.
\end{itemize}

\paragraph{Related work.}
Our work is closely related to three branches of literature. First, prior work on machine learning in social applications identifies limitations in LLM causal reasoning \citep{jin2024corr2cause,du2026ice} and privacy risks in processing personal narratives and adapting models \citep{staab2024beyond,marek2026benchmarking}. Combining model predictions with gold-standard data through bias-corrected estimators enables valid statistical inference \citep{egami2023using,angelopoulos2023prediction}, though label savings can be limited in LLM-based evaluation \citep{dorner2025limits}. Motivated by this literature, TRACE separates prediction from causal adjustment and uses predictions rather than individual records for cross-domain adaptation.
Second, the treatment effect literature develops flexible nuisance models primarily for structured covariates \citep{robins1994estimation,farrell2021deep,fan2024factor,fan2025factor}. In terms of text covariates, existing methods mostly rely on intermediate inputs for causal estimation \citep{dhawan2024end,guo2025aita,ma2026llm}. A separate line of work addresses data scarcity through transfer across related populations \citep{bica2022transfer,wei2025transfer,chai2026smart}. TRACE extends these approaches by predicting nuisance functions directly from raw text and transferring source predictions under population shift.
Third, recent advances in agent frameworks and reinforcement learning have enabled complex reasoning and long-horizon decision-making for LLM systems \citep{yao2022react,chung2026goedel,shao2024deepseekmath,shi2026odysseus}, and test-time learning improves these systems at deployment through feedback and accumulated experience without weight updates \citep{madaan2023self,shinn2023reflexion,agrawal2026gepa,zhang2026agentic,suzgun2026dynamic,ouyang2026reasoningbank,karten2026continual}. TRACE further shows how test-time context learning can optimize LLMs as nuisance function estimators for population-level causal inference.

% !TEX root = ../main.tex
\section{Causal Estimation from Text under Covariate and Posterior Shift}
\label{sec:problem_bcmk}

In this section, we first formulate the problem of target ATE estimation from text when the source and target populations may differ in both covariates and causal mechanisms in section \ref{sec:traditional_causal_estimation}. We then introduce TRACE-Bench, which serves as a benchmark for evaluating LLMs' ability to estimate the target ATE in section \ref{sec:aita_benchmark_main}.

\subsection{Problem Setup and Challenges}
\label{sec:traditional_causal_estimation}
Here we provide a rigorous but stylized mathematical formulation of the problem of interest. The problem that we studied is ATE estimation from text data under distribution shift. In this problem, the source distribution and the target distribution are different. Let $P$ and $Q$ denote the source and target distributions, respectively. We assume that the observations are independent samples
\[
\mathcal D^P = \{(X_i^P, T_i^P, Y_i^P)\}_{i = 1}^{n^P} \overset{\mathrm{i.i.d.}}{\sim}P,
\qquad
\mathcal D^Q = \{(X_j^Q, T_j^Q, Y_j^Q)\}_{j = 1}^{n^Q} \overset{\mathrm{i.i.d.}}{\sim}Q,
\]
where $n^P\gg n^Q$. For either domain $*\in\{P, Q\}$, $X^* \in \mathcal X$ is a pretreatment covariate, $T^*\in\{0, 1\}$ is a binary treatment, and $Y^*(0),Y^*(1)$ are the potential outcomes. We observe only $Y^* = T^*Y^*(1) + (1 - T^*)Y^*(0)$. Here, $\mathcal X$ is the space of open-ended pretreatment narratives. TRACE-AGENT reads a narrative $x\in\mathcal X$ directly. TRACE-NN uses a numerical representation map $\varphi:\mathcal X\to\RR^p$, with $\boldsymbol X^*=\varphi(X^*)$ and realized feature vector $\boldsymbol x=\varphi(x)$ (e.g., bag-of-words counts or text embeddings). We reserve unbolded $X,x$ for narratives and bold $\boldsymbol X,\boldsymbol x$ for numerical covariates.

For $* \in \{P, Q\}$, define the propensity score $\pi^*(x) = \PP_*(T^* = 1 \mid X^* = x)$ and outcome regressions $\mu_t^*(x) = \EE_*\{Y^*(t)\mid X^* = x\}$ for $t \in \{0, 1\}$. Under consistency, conditional unconfoundedness, and overlap, the ATE in the target population is identified as
\begin{equation}
    \tau^Q = \EE_Q\{Y^Q(1) - Y^Q(0)\}
    = \EE_Q\{\mu_1^Q(X^Q) - \mu_0^Q(X^Q)\}.
    \label{eq:ate}
\end{equation}
Section~\ref{sec:theory} states these conditions formally. We aim to estimate $\tau^Q$ when the source sample is large, but the target sample is small. Because $\tau^Q$ is a population quantity, estimating it requires the target nuisance functions $\pi^Q, \mu_0^Q,$ and $\mu_1^Q$, rather than a collection of unrelated judgments about individual narratives.

The large source sample is useful only if its information transfers to the target domain. Yet the two domains need not agree: \emph{covariate shift}, $P_X \ne Q_X$, changes the distribution of the narratives, while \emph{posterior shift}, $(\pi^P, \mu_0^P, \mu_1^P) \ne (\pi^Q, \mu_0^Q, \mu_1^Q)$, changes the treatment or outcome mechanisms. Pooling the samples or applying a source-only model can then introduce bias. At the other extreme, fitting all three nuisance functions on the small target sample can be unstable.

The textual covariates make this transfer problem harder. Information about confounding may be spread across the people involved, their relationships, the order of events, and the surrounding context. An estimator must recover this information consistently across many narratives before estimating a population effect. To formalize what is transferred, let $\boldsymbol s^*(x)=(\pi^*(x),\mu_0^*(x),\mu_1^*(x))$ denote the nuisance signal in domain $*$. We use the source estimates $\widehat{\boldsymbol s}^{P}(x)$ together with the limited target data to estimate $\boldsymbol s^Q(x)$ and $\tau^Q$. Since the three nuisance functions may shift differently, the estimator must decide which source predictions to retain and which to correct or discard.

\subsection{TRACE-Bench: Text-Based Causal Estimation under Population Shift}
\label{sec:aita_benchmark_main}
The challenges above raise an empirical question: can an LLM estimate a target ATE from raw-text observations across shifted source and target populations? This question matters because understanding individual narratives does not guarantee an accurate population-level causal effect.

\begin{figure}[t]
\centering
\includegraphics[width=\textwidth]{\arxivpath 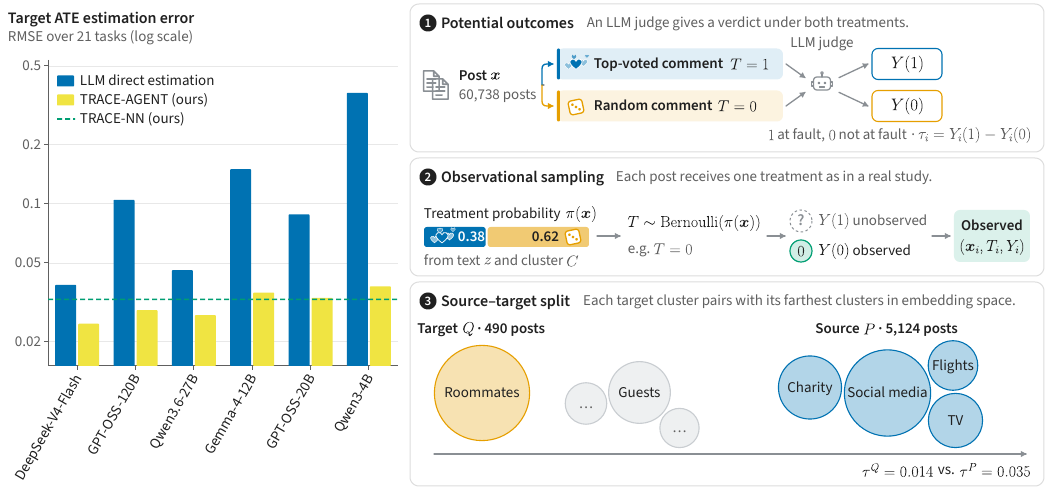}
\caption{TRACE-Bench overview. \textbf{Left:} ATE estimation error (RMSE over 21 tasks, log scale; lower is better). LLM direct estimation is less accurate than both TRACE methods with every foundation model. \textbf{Right:} Benchmark construction. An LLM judge gives both potential outcomes of each post. A text-dependent propensity score assigns one treatment per post, which yields observational data with a ground truth ATE. Source and target domains are distant topic clusters.}
\label{fig:trace_bench_overview}
\end{figure}

Existing benchmarks usually separate verbal causal reasoning from tabular analysis \citep{jin2024corr2cause,liu2024qrdata,hu2024infiagent}, so they do not test this capability. \textbf{TRACE-Bench} (\textbf{T}ext \textbf{R}easoning and \textbf{A}daptive \textbf{C}ausal \textbf{E}stimation Benchmark) fills the gap by retaining narratives as covariates, constructing shifted source and target populations, and scoring the target ATE against ground truth.

\begingroup
\begin{figure}[htbp]
\centering
\includegraphics[width=0.8\linewidth]{\arxivpath 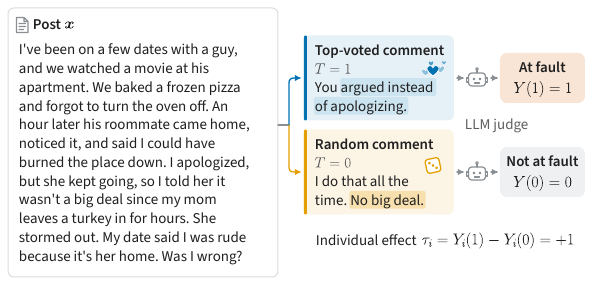}
\caption{Example post and paired potential outcomes used as ground truth.}
\label{fig:trace_bench_example}
\end{figure}
\textbf{Benchmark construction.} TRACE-Bench builds on $60{,}738$ social narratives from the moral-judgment dataset of \citet{guo2025aita}. Each unit is one post, as in Figure~\ref{fig:trace_bench_example}: $X$ is the post written before comment exposure, $T$ indicates exposure to the top-upvoted or a random comment, and $Y$ is the resulting LLM verdict. Following \citet{marmarelis2024a}, paired verdicts define $Y(1)$ and $Y(0)$, whose average target-population difference is $\tau^Q$, but each estimator observes only the outcome under one simulated treatment. We form 21 tasks by pairing each target topic cluster with semantically distant source clusters. Appendix~\ref{app:aita_benchmark} gives the full construction as well as posterior-shift diagnostics for propensity and outcome functions. Retaining both outcomes removes fitted counterfactual imputation as a potential source of evaluation bias.
\par\endgroup

\Needspace{10\baselineskip}
\paragraph{What TRACE-Bench reveals.} We ask six LLMs to estimate the target ATE directly from raw-text source and target records, without an explicit causal design. As Figure~\ref{fig:trace_bench_overview} shows, their RMSEs range from 0.0387 to 0.3653, all above the 0.0327 achieved by TRACE-NN; even the best model under direct estimation has about 18\% higher error. TRACE-NN is the neural branch of our framework, so this gap suggests that reading narratives alone is not enough to estimate population effects under domain shift; the information must also be organized through a causal estimation procedure. This gap motivates the shared TRACE pipeline developed next.

% !TEX root = ../main.tex
\section{TRACE: Shift-Adaptive Causal Estimation}
\label{sec:agentic_pipeline}
To address the limitations of existing LLM-based approaches, we introduce
\emph{TRACE} (\textbf{T}ext \textbf{R}easoning and \textbf{A}daptive \textbf{C}ausal \textbf{E}stimation). {TRACE} follows four stages: \emph{source learning}, \emph{shift diagnosis}, \emph{target adaptation}, and \emph{AIPW}. This framework is adapted to both agentic and neural settings for both text and numerical data: TRACE-AGENT implements the four stages by computations of an LLM from the given context and the source nuisance signal; TRACE-NN replaces the agentic components with factor-augmented neural networks taking numerical text representations and the source nuisance signal as inputs, which reduces the computational cost compared to an LLM (Figure~ \ref{fig:transfer_pipeline}).

\subsection{TRACE-AGENT}
\label{sec:acl_method}
TRACE-AGENT learns source contexts for propensity and outcome prediction, screens their usefulness on target data, and adapts them when needed. It then combines the target predictions with observed target treatments and outcomes through AIPW to estimate the target ATE.

\paragraph{Step 1: Source learning.}
Source learning estimates treatment and outcome probabilities from each narrative. Here $c$ is a natural-language instruction context supplied with narrative $x$ to the frozen LLM predictor $F_a(x;c)$. Let $\mathcal C_a^P$ be the candidate contexts and $D_{V,a}^P$ the source validation set for arm $a\in\{\pi,\mu\}$, where $\mu$ jointly predicts both outcomes. We choose a context $c$ as the natural-language instruction context by factual binary log loss $\mathcal L_a$ and use it to predict from $x$:
\begin{equation}
\begin{aligned}
  \widehat s_a^P(x)&=F_a(x;\widehat c_a^P), \qquad
  \widehat c_a^P&\in\arg\min_{c\in\mathcal C_a^P} \mathcal L_a\bigl(F_a(\cdot;c);D_{V,a}^P\bigr).
\end{aligned}
\label{eq:acl_source}
\end{equation}
The propensity call returns $\widehat s_\pi^P(x)=\widehat\pi^P(x)$; the joint outcomes call returns $\widehat s_\mu^P(x) = (\widehat\mu_0^P(x),\widehat\mu_1^P(x))$, the probabilities under $T=0$ and $T=1$ respectively, which together form the signal from source learning $\widehat{\boldsymbol s}^{P}(x) = (\widehat\pi^P(x), \widehat\mu_0^P(x),\widehat\mu_1^P(x))$. The propensity loss compares $\widehat\pi^P$ with observed $T$; the outcome loss compares only $\widehat\mu_T^P$ with observed $Y$. The reflective context search follows \citet{agrawal2026gepa}.

\paragraph{Step 2: Shift diagnosis.}
Shift diagnosis checks whether source predictions improve on a simple target baseline. For target fold $I_k$, use only labeled data $D_{-k}^Q$ outside the fold to compare source predictions with a constant predictor $\overline q_{a,-k}$. The baseline uses the Laplace-smoothed average $(1+\sum_{i=1}^n z_i)/(n+2)$ of $n$ observed binary labels: $T$ for propensity, and $Y$ separately among observations with $T=0$ and $T=1$ for outcomes. For outcomes, the loss scores only the prediction for each unit's observed treatment. Reuse arm $a\in\{\pi,\mu\}$ only if its mean factual binary log loss is lower by at least $\delta=0.01$:
\begin{equation}
G_{a,k}=\mathbf 1\!\left\{
\mathcal L_a(\widehat s_a^P;D_{-k}^Q)
\le \mathcal L_a(\overline q_{a,-k};D_{-k}^Q)-\delta
\right\},\qquad a\in\{\pi,\mu\}.
\label{eq:acl_gate}
\end{equation}
The constant baseline reflects target treatment and outcome rates without relying on the source model. Improving on this baseline by at least $\delta$ provides empirical evidence that source predictions retain useful information about the target conditional mechanisms despite possible posterior shift. Appendix~\ref{app:threshold_sensitivity} examines the choice of $\delta$ through sensitivity analysis around the selected value.

\paragraph{Step 3: Target adaptation.}
Target adaptation produces propensity and outcome predictions for each held-out target narrative. For an arm with $G_{a,k}=1$, we reuse the source score as the target prediction. For an arm with $G_{a,k}=0$, the reflection agent takes the current target context, the gate diagnostic, target prediction errors, and the source predictions on $D_{-k}^Q$, and returns the transferred context $\widehat c_{a,k}^{P\to Q}$. The frozen predictor then takes the held-out narrative $x$, $\widehat{\boldsymbol s}^{P}(x)$, and this context as input. With $\widehat s_\pi^P = \widehat\pi^P$ and
$\widehat s_\mu^P = (\widehat\mu_0^P,\widehat\mu_1^P)$, the output is
\begin{equation}
\widehat s_{a,k}^Q(x)=
\begin{cases}
\widehat s_a^P(x), & G_{a,k}=1,\\
F_a\!\left(x,\widehat{\boldsymbol s}^{P}(x);
\widehat c_{a,k}^{P\to Q}\right), & G_{a,k} = 0.
\end{cases}
\label{eq:acl_transfer}
\end{equation}
The propensity arm returns one target probability, and the outcome arm returns
two. Repeating the procedure across folds outputs one held-out
$\widehat\pi_i$, $\widehat\mu_{0,i}$, and $\widehat\mu_{1,i}$ for each target
observation.

\paragraph{Step 4: Augmented Inverse Propensity Weighting (AIPW) Estimator.}
In the end, we use the doubly robust Augmented Inverse Propensity Weighting (AIPW) estimator to combine the held-out probabilities and observed target $(T_i^Q,Y_i^Q)$ into one estimate of the target ATE. With propensities clipped away from zero and one, we compute the ATE estimate $\widehat{\tau}^Q$ on the target population by the AIPW estimator \citep{bang2005doubly,farrell2015robust} without calling any LLM:
\begin{equation}
\widehat\tau^Q = \frac{1}{n^Q}\sum_{i = 1}^{n^Q}\left[
\widehat\mu_{1, i} - \widehat\mu_{0, i}
+ \frac{T_i^Q(Y_i^Q - \widehat\mu_{1, i})}{\widehat\pi_i}
- \frac{(1-T_i^Q)(Y_i^Q - \widehat\mu_{0, i})}{1 - \widehat\pi_i}
\right].
\label{eq:aipw_estimator}
\end{equation}
Algorithm~\ref{alg:acl-context-learning} and Appendices~\ref{app:llm_details} and~\ref{app:prompts} give the context search, data splits, prompts, parsing rules, and computational settings for TRACE-AGENT.

\subsection{TRACE-NN: A Factor-Augmented Neural Special Case}
\label{sec:transfer_fiddle_method}

TRACE-NN implements TRACE with factor-augmented sparse neural networks (FAST-NNs) \citep{fan2025factor,fan2024factor} on high-dimensional numerical covariates, including text-derived features $\boldsymbol x=\varphi(x)$. Under the factor model $\boldsymbol x=\boldsymbol B\boldsymbol f+\boldsymbol u$, a FAST-NN predictor has the form $g(\boldsymbol x)=h([p^{-1}W^\top\boldsymbol x, \widebar T_M(\Theta_g^\top\boldsymbol x)])$, where the bounded ReLU network $h\in\mathcal G$ combines estimated factors with a sparsity-penalized covariate projection. TRACE-NN follows the four TRACE-AGENT stages:
\emph{(1) Source learning} fits source FAST-NNs for $\pi,\mu_0,\mu_1$ to produce $\widehat{\boldsymbol s}^{P}$ in place of source-context predictions;
\emph{(2) Shift diagnosis} uses a covariance gate \citep{chai2026smart} on unlabeled source and target data to choose pooled or target-only factors;
\emph{(3) Target adaptation} fits target FAST-NNs with those factors, sparse target features, and the matching source prediction $\widehat g^P(\boldsymbol x)$ using target labels; and \emph{(4) AIPW} combines the target nuisance estimates through \eqref{eq:aipw_estimator}.
Appendix~\ref{app:formal_theory} gives the full procedure, network architecture, and fitting objectives.

% !TEX root = ../main.tex
\section{Experiments and Ablation Studies}
We first describe TRACE-Bench evaluation and the LLM-agent and statistical baselines in section \ref{sec:exp_setup}. We then compare TRACE-AGENT and TRACE-NN with these baselines in section \ref{sec:main_results} before isolating the effects of prompt optimization and source-to-target transfer in section \ref{sec:ablation_studies}.

\subsection{Experimental setup}\label{sec:exp_setup}
In this section, we evaluate TRACE-NN and TRACE-AGENT on the 21 disjoint target-domain ATE estimation tasks in TRACE-Bench (Sections~\ref{sec:problem_bcmk} and \ref{sec:main_results}). We compare both methods with LLM agent and statistical ML baselines using root mean squared error (RMSE) across tasks. We also examine reflective prompt optimization and cross-domain transfer in TRACE-AGENT through ablation studies.

\textbf{LLM agent baselines.}
We compare TRACE with three baselines adapted from established LLM workflows.
\textbf{Direct estimation} uses tool-assisted interaction \citep{yao2022react} to inspect raw-text records through a file-reading tool and estimate the target ATE without a prescribed estimation procedure.
\textbf{Key information retrieval (KIR)} extracts task-relevant phrases from each narrative and uses the compressed narratives as prompt input for one-shot ATE prediction, following prior work on context compression \citep{xu2024recomp}.
\textbf{Plan-and-execute} uses a coding agent that plans before execution \citep{wang2023plan}.
The same foundation model acts first as planner and then as executor, specifying an estimation procedure and implementing it with sandboxed Python. We evaluate TRACE-AGENT and all three baselines with the six foundation models listed in Table~\ref{tab:aita-transfer-rmse}.

\textbf{Statistical ML baselines.}
\textbf{$\ell_1$-TCL} \citep{wei2025transfer} transfers TARNet \citep{shalit2017tarnet} or DragonNet \citep{shi2019adapting} through $\ell_1$-regularized training for doubly robust ATE estimation.
\textbf{Finetune Vanilla-NN} and \textbf{Finetune LASSO} replace FAST-NN in the TRACE-NN pretraining-finetuning pipeline with a fully connected ReLU network or LASSO, respectively.
\textbf{FIDDLE} \citep{fan2025factor} uses only source-domain or target-domain data without transfer.
All statistical ML methods, including TRACE-NN, represent each post by bag-of-words counts over the corpus vocabulary ($p=67{,}398$). Appendix~\ref{app:embedding_ablation} also compares these methods using text embeddings and hidden-layer representations from all six TRACE-AGENT backbones.

\begin{table}[t]
\centering
\small
\setlength{\tabcolsep}{1.5pt}
\renewcommand{\arraystretch}{1.08}
\newcommand{\se}[1]{\,{\scriptsize(#1)}}

\caption{
Target-domain ATE estimation RMSE on TRACE-Bench across 21 tasks (lower is better). Results use per-task median ATE estimates from three runs, with task-level bootstrap standard errors in parentheses.
\textbf{Top:} LLM methods evaluated with six models.
\textbf{Bottom:} Statistical ML methods.
}
\label{tab:aita-transfer-rmse}

\begin{tabular}{@{}c@{}}
\noalign{\hrule height\heavyrulewidth}
\begin{subtable}[c]{\linewidth}
\centering
\phantomcaption
\label{tab:aita-transfer-rmse-llm}
\begin{tabular*}{\linewidth}{@{\extracolsep{\fill}}lcccc@{}}
\addlinespace[2pt]
Model
& Direct estimation
& KIR
& Plan-and-execute
& \textbf{TRACE-AGENT (ours)} \\
\midrule
DeepSeek-V4-Flash & 0.0387\se{0.0051} & 0.0378\se{0.0041} & 0.0399\se{0.0047} & \textbf{0.0246}\se{0.0029} \\
GPT-OSS-120B      & 0.1046\se{0.0187} & 0.0357\se{0.0038} & 0.0460\se{0.0059} & \textbf{0.0288}\se{0.0034} \\
Qwen3.6-27B       & 0.0460\se{0.0042} & 0.0418\se{0.0063} & 0.0525\se{0.0091} & \textbf{0.0272}\se{0.0032} \\
Gemma-4-12B       & 0.1497\se{0.0209} & 0.1291$^\dagger$\se{0.0292} & 0.0909\se{0.0364} & \textbf{0.0354}\se{0.0047} \\
GPT-OSS-20B       & 0.0883\se{0.0122} & 0.0361\se{0.0037} & 0.0533\se{0.0079} & \textbf{0.0332}\se{0.0048} \\
Qwen3-4B          & 0.3653\se{0.0871} & 0.1079\se{0.0490} & 0.0720\se{0.0164} & \textbf{0.0381}\se{0.0036} \\
\addlinespace[2pt]
\end{tabular*}
\end{subtable} \\
\noalign{\hrule height\heavyrulewidth}
\begin{subtable}[c]{\linewidth}
\centering
\phantomcaption
\label{tab:aita-transfer-rmse-sml}
\begin{tabular*}{\linewidth}{@{\extracolsep{\fill}}ccccccc@{}}
\addlinespace[2pt]
\makecell{$\ell_1$-TCL\\(DragonNet)}
& \makecell{$\ell_1$-TCL\\(TARNet)}
& \makecell{Finetune\\LASSO}
& \makecell{Finetune\\Vanilla-NN}
& \makecell{FIDDLE\\(source-only)}
& \makecell{FIDDLE\\(target-only)}
& \makecell{\textbf{TRACE-NN}\\\textbf{(ours)}} \\
\midrule
0.0625\se{0.0089} & 0.0342\se{0.0041} & 0.0440\se{0.0048} & 0.0863\se{0.0152} & 0.0457\se{0.0056} & 0.0368\se{0.0042} & \textbf{0.0327}\se{0.0036} \\
\addlinespace[2pt]
\end{tabular*}
\end{subtable} \\
\noalign{\hrule height\heavyrulewidth}
\end{tabular}

\vspace{2pt}
\parbox{\linewidth}{%
\footnotesize\raggedright
$^\dagger$16/21 tasks; remaining runs returned no parsable estimate.
}
\end{table}

\subsection{Main results}
\label{sec:main_results}
The results of our main experiments are reported in Table \ref{tab:aita-transfer-rmse}, from which we have the following observations.

\textbf{TRACE-AGENT improves ATE estimation accuracy and reduces sensitivity to the foundation model.}
As shown in Table~\ref{tab:aita-transfer-rmse}, TRACE-AGENT achieves the lowest reported RMSE among LLM methods, with substantially less variation across models. The baseline results suggest that translating individual records into population-level effect estimates remains challenging for general-purpose agents, as a simple difference-in-means (DiM) estimator ($\bar{Y}_{T=1}-\bar{Y}_{T=0}$) in the target domain achieves a better RMSE (0.0375) than 16 of 18 reported baseline agent configurations. The results of Plan-and-execute further suggest that, even when an LLM selects a standard estimator for the ATE estimation, difficulties remain in downstream model selection and training (see Appendix~\ref{app:baseline_agent_analysis}). TRACE-AGENT addresses these difficulties through a structured procedure for propensity and outcome prediction, target adaptation, and doubly robust aggregation.

\textbf{TRACE-NN achieves competitive accuracy with compact prediction models.}
TRACE-NN achieves the lowest RMSE among statistical ML methods and outperforms all general-purpose agent configurations. It also surpasses TRACE-AGENT with Qwen3-4B, Gemma-4-12B, and GPT-OSS-20B. These results show that TRACE can achieve competitive ATE estimation with a compact neural predictor and bag-of-words covariates. Its advantage over the fine-tuning baselines and source-only or target-only FIDDLE is consistent with the benefit of combining factor-based prediction, source learning, and target adaptation.

\textbf{TRACE is robust across prediction models and data settings.}
TRACE-NN and TRACE-AGENT use the same estimation framework with neural networks and LLM predictors, respectively. Both implementations use source information to improve target-domain prediction and combine the resulting nuisance estimates through doubly robust aggregation. Appendix~\ref{app:peerread} further evaluates both TRACE implementations on PeerRead with analytically generated outcomes under temporal and outcome-mechanism shifts. Appendices~\ref{sec:simulation} and~\ref{sec:news-exp} provide additional validation through the TRACE-NN implementation. Together with the TRACE-Bench results, these experiments support the versatility of TRACE and the robustness of its statistical design across the evaluated prediction models and data settings.

\begin{figure}[htbp]
    \centering
    
    \includegraphics[width=0.54\linewidth]{\arxivpath 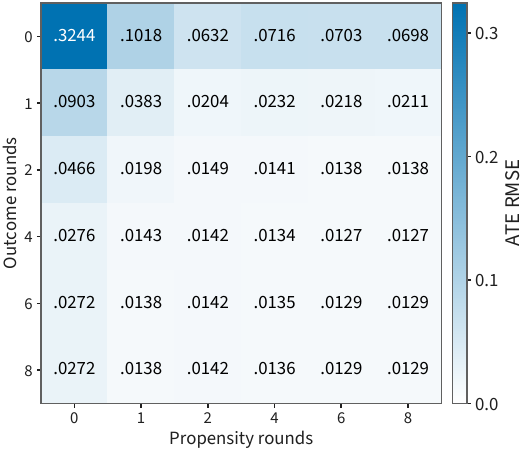}
    \caption{Source-only ATE RMSE vs. prompt-optimization budgets (Qwen3-4B) over 21 tasks, using per-task medians of three runs.}
    \label{fig:prompt-optimization-ablation}
    
\end{figure}

\subsection{Ablation studies}
\label{sec:ablation_studies}

Our ablation studies address two questions: (1) How does reflective prompt optimization affect ATE estimation? (2) Does learning from source data improve target-domain estimation over learning from target data alone?

\textbf{Reflective prompt optimization improves ATE accuracy, with diminishing gains from additional rounds.}
In a source-only ablation with Qwen3-4B, we independently vary the propensity and outcome optimization budgets from 0 to 8 rounds to isolate these gains from transfer (Figure~\ref{fig:prompt-optimization-ablation}). The initial prompts yield high ATE error, while one round per estimator reduces RMSE by 88.2\%. Further optimization of both estimators yields complementary gains, but improvements beyond four rounds per estimator are modest. Examples of learned source and target contexts illustrate the optimized prediction rules (Appendix~\ref{app:prompts_agent}).

\begin{table}[t]
\centering
\footnotesize
\setlength{\tabcolsep}{1pt}
\renewcommand{\arraystretch}{1.08}
\caption{TRACE-AGENT transfer versus target-only context learning on TRACE-Bench.
``Target only'' learns contexts from target data alone with the same stage-3 (target context optimization) budget.
(a) ATE RMSE across 21 tasks, using median estimates from three runs per task.
(b) Held-out MSE against oracle probabilities, pooled across six models by TRACE-AGENT's gate decision.
``Relearn'' updates the target prompt using target prediction errors and source predictions, then uses the updated prompt and source predictions to make target predictions.
``Reuse'' applies the source-learned context to target narratives without adaptation when the gate selects reuse.
Lower is better.}
\label{tab:shift_adaptive_ablation}
\begin{subtable}[t]{0.42\textwidth}
    \centering
    \caption{ATE estimation RMSE}
    \label{tab:acl_target_only}
    \begin{tabular*}{\linewidth}{@{\extracolsep{\fill}}lcc@{}}
        \toprule
        Model & TRACE-AGENT & Target only \\
        \midrule
        DeepSeek-V4  & \textbf{0.0246} & 0.0270 \\
        Gemma-4-12B  & \textbf{0.0354} & 0.0362 \\
        GPT-OSS-120B & \textbf{0.0288} & 0.0326 \\
        GPT-OSS-20B  & \textbf{0.0332} & 0.0363 \\
        Qwen3.6-27B  & \textbf{0.0272} & 0.0276 \\
        Qwen3-4B     & \textbf{0.0381} & 0.0493 \\
        \bottomrule
    \end{tabular*}
\end{subtable}\hfill
\begin{subtable}[t]{0.56\textwidth}
    \centering
    \caption{Nuisance prediction MSE}
    \label{tab:acl_transfer_ablation}
    \begin{tabular*}{\linewidth}{@{\extracolsep{\fill}}llcc@{}}
        \toprule
        Gate decision & Prediction & TRACE-AGENT & Target only \\
        \midrule
        \multirow{3}{*}{Relearn}
        & Factual & \textbf{0.15326} & 0.15960 \\
        & Counterfactual & \textbf{0.15754} & 0.16458 \\
        & Propensity & \textbf{0.00812} & 0.01543 \\
        \multirow{3}{*}{Reuse}
        & Factual & \textbf{0.13583} & 0.13891 \\
        & Counterfactual & \textbf{0.13776} & 0.14094 \\
        & Propensity & \textbf{0.00758} & 0.01527 \\
        \bottomrule
    \end{tabular*}
\end{subtable}
\end{table}

\textbf{Source learning improves target-domain ATE estimation beyond target-only context learning.}
Under the same stage-3 optimization budget, TRACE-AGENT achieves lower ATE RMSE than target-only context learning across all six foundation models (Table~\ref{tab:acl_target_only}). Held-out nuisance predictions pooled across models also have lower MSE for factual outcomes, counterfactual outcomes, and propensity scores, both when the gate reuses source-context predictions and when it invokes target adaptation (Table~\ref{tab:acl_transfer_ablation}). The largest relative gains are in propensity estimation, with MSE reduced by roughly half in both groups. These results support the benefit of source information through selective reuse and target-specific adaptation. We further examine sensitivity to the reuse threshold $\delta$ and TRACE-NN's covariance threshold $\delta_x$ in Appendix~\ref{app:threshold_sensitivity}. Appendix~\ref{app:additional_baselines} adds CausalBERT, target-only and pooled-baseline comparisons, and ablations of context learning and AIPW aggregation.

% !TEX root = ../main.tex
\section{Statistical Grounding}\label{sec:theory}
Under the setup of Section~\ref{sec:problem_bcmk}, we establish double robustness of the AIPW estimator $\widehat{\tau}^Q$ in \eqref{eq:aipw_estimator}, which is shared by TRACE-NN and TRACE-AGENT.

\begin{assumption}[Causal identification]\label{assumption:causal_id}
For each $* \in \{P,Q\}$: (i) (Unconfoundedness) $T^*$ is independent of $(Y^*(0), Y^*(1))$ given $X^*$; (ii) (Overlap) there exists a universal constant $\alpha \in (0,1/2)$ such that $\pi^*(x) \in (\alpha, 1-\alpha)$ for all $x \in \mathcal X$.
\end{assumption}

Assumption~\ref{assumption:causal_id} gives the standard conditions for identifying the ATE from observational data \citep{rosenbaum1983central}. In TRACE-Bench, treatment is sampled independently of the paired potential outcomes conditional on the assignment covariates, with propensities bounded away from zero and one. Thus, the controlled assignment ensures unconfoundedness and overlap for the benchmark estimand (Appendix~\ref{app:aita_benchmark}). For TRACE-NN on text, the fitted nuisance functions in this section are understood as functions of the narrative through composition with $\varphi$. The following result assumes that the nuisance estimates converge to fixed limit functions in both population and empirical norms. It allows some of these limits to be misspecified: consistency of the target ATE estimator requires only that either both outcome limits or the propensity limit equal their true counterparts.

\begin{theorem}[Double robustness]\label{thm:double_robustness}
Suppose Assumption~\ref{assumption:causal_id} holds. Fix $0<\underline\alpha\le\alpha$ with $\underline\alpha<1/2$, and clip $\widehat\pi^Q$ to $[\underline\alpha,1-\underline\alpha]$. Let $Q_X$ denote the target covariate marginal. Assume $\EE_Q[Y^2]<\infty$, $\mu_t^{Q,*}\in L_2(Q_X)$ for $t\in\{0,1\}$, and $\pi^{Q,*}(x)\in[\underline\alpha,1-\underline\alpha]$ $Q_X$-a.s.  Let $Q_{X,n^Q}$ be its empirical distribution and define $\|g\|_{Q_X,2}^2:=\int g(x)^2\,dQ_X(x)$, $\|g\|_{Q_{X,n^Q},2}^2 :=\frac{1}{n^Q}\sum_{j=1}^{n^Q}g(X_j^Q)^2$. Suppose further that the estimators converge to limit functions $\mu_0^{Q,*},\mu_1^{Q,*},\pi^{Q,*}$ in both the population and empirical norms: $\|\widehat\mu_t^Q-\mu_t^{Q,*}\|_{Q_X,2}+\|\widehat\mu_t^Q-\mu_t^{Q,*}\|_{Q_{X,n^Q},2}=o_p(1),\ t\in\{0,1\}$, $\|\widehat\pi^Q-\pi^{Q,*}\|_{Q_X,2}+\|\widehat\pi^Q-\pi^{Q,*}\|_{Q_{X,n^Q},2}=o_p(1)$. Then, if either (i) $\mu_t^{Q,*} = \mu_t^Q$ a.s.\ for $t \in \{0,1\}$, or (ii) $\pi^{Q,*} = \pi^Q$ a.s., the AIPW estimator \eqref{eq:aipw_estimator} satisfies $\widehat{\tau}^Q - \tau^Q = o_p(1)$.
\end{theorem}

Under its convergence conditions, Theorem~\ref{thm:double_robustness} ensures consistency when either both outcome models or the propensity model are consistently estimated, allowing the other component to be misspecified. The result applies to either realization of TRACE when these conditions hold. The proof uses the standard AIPW bias decomposition \citep{robins1994estimation,bang2005doubly} and is given in Appendix~\ref{app:proof_dr}.

% !TEX root = ../main.tex
\section{Discussion, Limitations, and Broader Implications}
TRACE-Bench and TRACE serve as a starting point for studying causal estimation from unstructured data under population shift by language models. The evaluation includes Reddit narratives and PeerRead scientific papers under topic, temporal, and outcome-mechanism shifts, with constructed outcomes that permit evaluation against known causal effects.

Future work should study more post-training across source--target tasks and extend the framework to multimodal covariates or predictions from multiple specialized models. These directions can make agentic causal estimates more robust, auditable, and broadly applicable. Applications to observational studies also require causal identification to be justified through the study design and available covariates. Estimating ATEs with text covariates is important for policy evaluation in economics, treatment evaluation in biomedicine, and the study of political communication and public opinion in political science, where relevant information may be recorded in unstructured text. TRACE provides a foundation for addressing these applied questions under population shift by adapting source information to populations with limited target data, helping connect text-based causal estimation to decisions in these fields.

\subsection*{AI use statement}
In this work, we used generative AI tools for generating synthetic datasets, implementing methods, cleaning and reformatting datasets, and supporting qualitative and thematic data analysis.
We have not used generative AI tools for developing theoretical models or conceptual frameworks, formulating mathematical claims, providing critical ingredients for proving mathematical claims, assisting in the writing of proofs, proposing or refining hypotheses, designing or providing feedback on research methodology or experiments, or interpreting results.
Translation assistance is not applicable to this work.
Additionally, we used generative AI tools for modifying scientific figures or images and editing the manuscript to improve readability.
We have reviewed all AI-assisted work. Two authors double-checked and edited the AI-generated results and implemented tests to verify them.
We take responsibility for the final content of this work, including text, claims, or artifacts produced with the aid of generative AI.

\subsection*{Ethics statement}
Our study uses an existing research dataset derived from publicly available Reddit posts and released by prior work. We do not directly collect data from or interact with Reddit users, and we do not attempt to identify or contact individual authors. Usernames are anonymized, and we report only aggregate results without revealing individual-level information. As the narratives may contain sensitive or offensive content, we avoid reproducing identifiable information and use the data solely in accordance with the source dataset's research terms.

\subsection*{Reproducibility statement}
Appendix~\ref{app:aita_benchmark} describes each step of the TRACE-Bench construction, including the embeddings, topic clustering, domain splitting, treatment simulation, and random seed.
Section~\ref{sec:acl_method} and Algorithm~\ref{alg:acl-context-learning} specify TRACE-AGENT, and Appendix~\ref{app:llm_details} gives its data splits, budgets, parsing rules, and the foundation model checkpoints and decoding settings. 
All prompts for TRACE-AGENT and the LLM baselines are listed in Appendix~\ref{app:prompts}.
Section~\ref{sec:transfer_fiddle_method} and Appendix~\ref{app:formal_theory} describe TRACE-NN, and Appendix~\ref{app:implementation_details} reports the hyperparameters of TRACE-NN and the statistical ML baselines. 
Appendix~\ref{app:eval_protocol} states the evaluation protocol and hardware.
Section~\ref{sec:theory} states the double-robustness theorem and its conditions, and Appendix~\ref{app:proof_dr} provides the proof.

\bibliography{\arxivpath reference}
\bibliographystyle{plainnat}

\clearpage
\appendix
% !TEX root = ./main.tex
% !TEX root = ../main.tex
\section{Overview of Appendix}

Appendix~\ref{app:formal_theory} gives the detailed TRACE-NN architecture,
factor projections, and source and target fitting objectives.
Appendix~\ref{app:proof_dr} proves the double-robustness result in
Theorem~\ref{thm:double_robustness}.
Appendix~\ref{app:exp_details} gives implementation and benchmark details, posterior-shift diagnostics, and prompts with learned context examples.
Appendix~\ref{app:add_num_result} reports baseline analyses, text representation comparisons, component ablations, threshold sensitivity analyses, and experiments on PeerRead, controlled simulation, and the semi-synthetic News benchmark.

% !TEX root = ../main.tex
\section{TRACE-NN: Detailed Procedure}
\label{app:formal_theory}
This appendix specifies the TRACE-NN architecture and the four-stage procedure summarized in Section~\ref{sec:transfer_fiddle_method}. Here $\boldsymbol x$ denotes numerical covariates; for text observations, $\boldsymbol x_i^*=\varphi(X_i^*)$ for $*\in\{P,Q\}$.

\subsection{TRACE-NN Method Overview}
\label{app:trace_nn_overview}
TRACE-NN follows the four stages in Section~\ref{sec:transfer_fiddle_method}. It uses labeled source data to learn nuisance functions, separate unlabeled source and target covariates to choose a factor representation, and labeled target data to adapt the source predictions. The steps are:
\begin{enumerate}[leftmargin=*,itemsep=2pt,topsep=2pt]
\item \textbf{Source learning.} Estimate a source factor projection from the unlabeled source covariates. Fit separate source FAST-NNs for propensity $\pi^P$ and outcomes $\mu_0^P,\mu_1^P$ using the labeled source data. Applied to a target covariate vector $\boldsymbol x$, they produce the source signal $\widehat{\boldsymbol s}^{P}(\boldsymbol x)=(\widehat\pi^P(\boldsymbol x), \widehat\mu_0^P(\boldsymbol x),\widehat\mu_1^P(\boldsymbol x))$.

\item \textbf{Shift diagnosis.} Compare the target covariance with the pooled source--target covariance, both estimated from reserved unlabeled samples. When they are close, use the pooled covariance to estimate target factors; otherwise, use the target covariance. The leading eigenvectors of the chosen matrix yield $\widehat{\boldsymbol W}^{TL}$ and the target factor surrogate $\widehat{\boldsymbol f}^Q(\boldsymbol x)=p^{-1}(\widehat{\boldsymbol W}^{TL})^\top\boldsymbol x$. This gate selects the factor representation; source nuisance predictions remain available in either case.

\item \textbf{Target adaptation.} For each $g\in\{\pi,\mu_0,\mu_1\}$, fit a target FAST-NN using the target factor surrogate, a sparse target covariate projection, and the matching source prediction $\widehat g^P(\boldsymbol x)$:
\[
\widehat g^Q(\boldsymbol x)=\widehat h_g\!\left( \left[\widehat{\boldsymbol f}^Q(\boldsymbol x), \widebar T_M((\widehat{\boldsymbol\Theta}_g^Q)^\top\boldsymbol x), \widehat g^P(\boldsymbol x)\right]\right).
\]
Target treatment labels train propensity, and observed outcomes within each treatment group train the outcome models. Each network can retain, correct, or ignore its source prediction.

\item \textbf{AIPW.} Combine the three fitted target nuisance functions with observed target treatments and outcomes using \eqref{eq:aipw_estimator} to estimate $\tau^Q$. The reported experiments fit target networks on the full target sample.
\end{enumerate}
The following subsections specify the network architecture, factor projections, and fitting objectives. Appendix~\ref{app:implementation_details} reports the experimental hyperparameters and optimization settings.

\subsection{Factor Representation and Network Architecture}
\label{app:formal_setup}
TRACE-NN uses a factor representation of the source and target covariates,
\begin{equation}\label{eq:factor_structure}
\boldsymbol{x}^P=\boldsymbol B^P\boldsymbol f^P+\boldsymbol u^P,
\qquad
\boldsymbol{x}^Q=\boldsymbol B^Q\boldsymbol f^Q+\boldsymbol u^Q,
\end{equation}
where $\boldsymbol B^*\in\mathbb R^{p\times r}$ contains factor loadings, $\boldsymbol f^*\in\mathbb R^r$ contains latent factors, and $\boldsymbol u^*\in\mathbb R^p$ contains residual covariate variation, for $*\in\{P,Q\}$. A FAST-NN combines estimated factors with a learned sparse projection of the raw covariates. At the target stage, the matching source nuisance prediction is an additional input.

\paragraph{Deep ReLU networks.} The estimators are built from fully connected deep neural networks with ReLU activation $\sigma(\cdot) = \max\{\cdot, 0\}$. For input dimension~$d$, depth~$L$, width~$N$, output truncation level~$M$, and weight bound~$B$, the deep ReLU network class is
\begin{equation*}
\begin{aligned}
\mathcal{G}(d,L,N,M,B) = \bigl\{\tilde{g}(\boldsymbol{x}) = \operatorname{trun}_M(g(\boldsymbol{x})) :\ &g = \mathcal{L}_{L+1} \circ \bar{\sigma}_L \circ \mathcal{L}_L \circ \cdots \circ \bar{\sigma}_1 \circ \mathcal{L}_1,\\
&\|\boldsymbol{W}_\ell\|_{\max} \le B,\ \|\boldsymbol{b}_\ell\|_{\max} \le B \bigr\},
\end{aligned}
\end{equation*}
where $\mathcal{L}_\ell(\boldsymbol{z}) = \boldsymbol{W}_\ell \boldsymbol{z} + \boldsymbol{b}_\ell$ are affine maps with $\boldsymbol{W}_\ell \in \mathbb{R}^{d_\ell \times d_{\ell-1}}$, hidden dimensions $(d_0, d_1, \ldots, d_{L+1}) = (d, N, \ldots, N, 1)$, $\bar{\sigma}_\ell$ applies ReLU element-wise, and $\operatorname{trun}_M(z) = \operatorname{sign}(z) \cdot \min\{|z|, M\}$.

For source fitting, the network class is $\mathcal G(\bar r+N^P,L^P,N^P,M,B^P)$; for target fitting, it is $\mathcal G(\bar r+N+1,L,N,M,B)$. Here $\bar r$ is the number of estimated factors, and the superscript $P$ distinguishes source network settings from target settings. The source and target sparsity weights are $\lambda^P$ and $\lambda$, respectively.

\subsection{The TRACE-NN Procedure}
\label{app:formal_method}
In addition to the labeled analysis samples $\mathcal D^P$ and $\mathcal D^Q$, the procedure uses independent covariate-only samples
\[
\mathcal U^P=\{\boldsymbol x_i^{P,\mathrm{DP}}\}_{i\in[m^P]},
\qquad
\mathcal U^Q=\{\boldsymbol x_j^{Q,\mathrm{DP}}\}_{j\in[m^Q]}.
\]
Here $\mathcal U^P$ and $\mathcal U^Q$ are i.i.d. from the source and target covariate marginals, respectively, and are mutually independent and independent of $\mathcal D^P\cup\mathcal D^Q$.  In the implementation they are reserved unlabeled splits.  Here DP denotes diversified projection. The sizes $m^P,m^Q$ refer to the projection samples, whereas $n^P,n^Q$ denote the labeled sample sizes used for nuisance fitting and AIPW estimation.

\paragraph{Diversified projection matrices.} Following \citet[Section~3.2]{chai2026smart}, we compute the covariance matrices from the independent DP samples as follows:
\begin{align*}
    \widehat{\boldsymbol{\Sigma}}^P_{\mathrm{DP}}
    &= \frac{1}{m^P} \sum_{i=1}^{m^P}
    \boldsymbol{x}_i^{P,\mathrm{DP}}(\boldsymbol{x}_i^{P,\mathrm{DP}})^\top,
    \qquad
    \widehat{\boldsymbol{\Sigma}}^Q_{\mathrm{DP}}
    = \frac{1}{m^Q} \sum_{j=1}^{m^Q}
    \boldsymbol{x}_j^{Q,\mathrm{DP}}(\boldsymbol{x}_j^{Q,\mathrm{DP}})^\top,\\
    \widehat{\boldsymbol{\Sigma}}^A_{\mathrm{DP}}
    &= \frac{m^P}{m^P + m^Q} \widehat{\boldsymbol{\Sigma}}^P_{\mathrm{DP}}
    + \frac{m^Q}{m^P + m^Q} \widehat{\boldsymbol{\Sigma}}^Q_{\mathrm{DP}},
\end{align*}
and select
\begin{align*}
    \widehat{\boldsymbol{\Sigma}}^{TL}_{\mathrm{DP}} = \begin{cases}
    \widehat{\boldsymbol{\Sigma}}^A_{\mathrm{DP}}, & \text{if } p^{-1} \|\widehat{\boldsymbol{\Sigma}}^Q_{\mathrm{DP}} - \widehat{\boldsymbol{\Sigma}}^A_{\mathrm{DP}}\|_F \leq \delta_x, \\
    \widehat{\boldsymbol{\Sigma}}^Q_{\mathrm{DP}}, & \text{otherwise},
\end{cases}
\end{align*}
where $\delta_x>0$ controls source borrowing in the covariance gate, separately from the TRACE-AGENT loss margin $\delta$. When source and target share similar latent structure, pooling can improve the stability of factor estimation. When their covariance structures differ substantially, the target-only fallback avoids imposing the pooled structure on the target. Thus, $\delta_x$ controls the trade-off between borrowing source information and limiting covariance distortion.

Let $\widehat{\boldsymbol v}_1^{TL},\ldots,\widehat{\boldsymbol v}_{\bar r}^{TL}$ be the top-$\bar r$ eigenvectors of $\widehat{\boldsymbol\Sigma}^{TL}_{\mathrm{DP}}$ and set
\begin{align}\label{eq:W_TL}
    \widehat{\boldsymbol{W}}^{TL} = p^{1/2}[\widehat{\boldsymbol{v}}_1^{TL}, \ldots, \widehat{\boldsymbol{v}}_{\bar{r}}^{TL}].
\end{align}
Similarly, define $\widehat{\boldsymbol W}^P=p^{1/2}[\widehat{\boldsymbol v}_1^P,\ldots, \widehat{\boldsymbol v}_{\bar r}^P]$ from the top-$\bar r$ eigenvectors of $\widehat{\boldsymbol\Sigma}^P_{\mathrm{DP}}$. The factor surrogates are
\[
\widehat{\boldsymbol f}_i^P
=p^{-1}(\widehat{\boldsymbol W}^P)^\top\boldsymbol x_i^P,
\qquad
\widehat{\boldsymbol f}_j^Q
=p^{-1}(\widehat{\boldsymbol W}^{TL})^\top\boldsymbol x_j^Q.
\]
\paragraph{Source model estimation.} Following the selector classes in \citet[Appendix~G]{fan2024factor} and \citet[Appendix~B.1]{chai2026smart}, all source and target candidate selectors satisfy
\begin{equation}\label{eq:selector_weight_bound}
\|\boldsymbol\Theta_g^P\|_{\max}\le B^P,\qquad
\|\boldsymbol\Theta_g^Q\|_{\max}\le B,\qquad
g\in\{\pi,\mu_0,\mu_1\},
\end{equation}
where $\|\boldsymbol\Theta\|_{\max}:=\max_{j,k}|\Theta_{jk}|$ and $B^P,B$ are the respective network weight bounds. These bounds are part of the optimization domains below. The source propensity and outcome models are estimated with FAST-NN:
\begin{equation}\label{eq:source_estimate}
\begin{aligned}
    \widehat{\pi}^P(\cdot), \widehat{\boldsymbol{\Theta}}^P_\pi &= \underset{\substack{\pi \in \mathcal{G}(\cdot)\\ \boldsymbol{\Theta}_\pi^P \in [-B^P,B^P]^{p \times N^P}}}{\arg \min} \frac{1}{n^P} \sum_{i = 1}^{n^P} \left( T_i^P - \pi \left( \left[ \widehat{\boldsymbol{f}}_i^P, \widebar{T}_M((\boldsymbol{\Theta}_\pi^P)^\top \boldsymbol{x}_i^P) \right] \right) \right)^2\\
    &\qquad\qquad + \lambda^P \sum_{i, j} \psi_\eta ( \boldsymbol{\Theta}_{\pi, i, j}^P),\\[2pt]
    \widehat{\mu}_t^P(\cdot), \widehat{\boldsymbol{\Theta}}^P_{\mu_t} &= \underset{\substack{\mu_t \in \mathcal{G}(\cdot)\\ \boldsymbol{\Theta}_{\mu_t}^P \in [-B^P,B^P]^{p \times N^P}}}{\arg \min} \frac{1}{n^P_t} \sum_{i: T_i^P = t} \left(y_i^P - \mu_t \left( \left[ \widehat{\boldsymbol{f}}_i^P, \widebar{T}_M((\boldsymbol{\Theta}_{\mu_t}^P)^\top \boldsymbol{x}_i^P) \right] \right) \right)^2\\
    &\qquad\qquad + \lambda^P \sum_{i, j} \psi_\eta (\boldsymbol{\Theta}_{\mu_t, i, j}^P),
\end{aligned}
\end{equation}
where $t \in \{0, 1\}$, $n^P_t = \sum_{i=1}^{n^P} \boldsymbol{1}(T_i^P = t)$, and $\widebar{T}_M(\cdot)$ applies $\operatorname{trun}_M$ entrywise. The clipped-$\ell_1$ penalty of FAST-NN \citep{fan2024factor} is
\begin{equation}\label{eq:fastnn_penalty}
\psi_\eta(z):=\min\{|z|/\eta,1\},
\qquad
J_\eta(\boldsymbol\Theta):=\sum_{j,k}\psi_\eta(\Theta_{jk}).
\end{equation}
The variable selection matrices $\boldsymbol{\Theta}$ pass learned combinations of raw covariates to the network alongside the factor surrogates, with sparsity encouraged by the penalty.

\paragraph{Target model finetuning.} Applying the source models to the target covariates yields pretrained signals
\begin{align*}
    \widehat{s}_{\pi}(\boldsymbol{x}_j^Q) &= \widehat{\pi}^P \left( \left[p^{-1}(\widehat{\boldsymbol{W}}^P)^\top \boldsymbol{x}_j^Q, \widebar{T}_M((\widehat{\boldsymbol{\Theta}}_\pi^P)^\top \boldsymbol{x}_j^Q) \right] \right),\\
    \widehat{s}_{\mu_t}(\boldsymbol{x}_j^Q) &= \widehat{\mu}_t^P\left( \left[p^{-1}(\widehat{\boldsymbol{W}}^P)^\top \boldsymbol{x}_j^Q, \widebar{T}_M((\widehat{\boldsymbol{\Theta}}_{\mu_t}^P)^\top \boldsymbol{x}_j^Q) \right] \right), \quad j \in [n^Q], \ t \in \{0, 1\}.
\end{align*}
The source models remain fixed. The target networks $h_\pi,h_{\mu_t}\in\mathcal G(\bar r+N+1,L,N,M,B)$ are fitted with the pretrained signals as additional inputs:
\begin{equation}\label{eq:target_estimate}
\begin{aligned}
    \widehat{h}_\pi(\cdot), \widehat{\boldsymbol{\Theta}}^Q_\pi &= \underset{\substack{h_\pi (\cdot)\\ \boldsymbol{\Theta}_\pi^Q \in [-B,B]^{p\times N}}}{\arg \min} \frac{1}{n^Q} \sum_{j = 1}^{n^Q} \left(T_j^Q - h_\pi \left( \left[ \widehat{\boldsymbol{f}}_j^Q, \widebar{T}_M((\boldsymbol{\Theta}_\pi^Q)^\top \boldsymbol{x}_j^Q), \widehat{s}_{\pi}(\boldsymbol{x}_j^Q) \right] \right) \right)^2\\
    &\qquad\qquad + \lambda \sum_{i, j} \psi_\eta (\boldsymbol{\Theta}_{\pi, i, j}^Q),\\[2pt]
    \widehat{h}_{\mu_t}(\cdot), \widehat{\boldsymbol{\Theta}}^Q_{\mu_t} &= \underset{\substack{h_{\mu_t} (\cdot)\\ \boldsymbol{\Theta}_{\mu_t}^Q \in [-B,B]^{p\times N}}}{\arg \min} \frac{1}{n^Q_t} \sum_{j: T_j^Q = t} \left(y_j^Q - h_{\mu_t} \left( \left[ \widehat{\boldsymbol{f}}_j^Q, \widebar{T}_M((\boldsymbol{\Theta}_{\mu_t}^Q)^\top \boldsymbol{x}_j^Q), \widehat{s}_{\mu_t}(\boldsymbol{x}_j^Q) \right] \right) \right)^2\\
    &\qquad\qquad + \lambda \sum_{i, j} \psi_\eta (\boldsymbol{\Theta}_{\mu_t, i, j}^Q),
\end{aligned}
\end{equation}
where $n^Q_t = \sum_{j = 1}^{n^Q} \boldsymbol{1}(T_j^Q = t)$. The final finetuned estimators for the target domain are
\begin{equation}\label{eq:target_model}
\begin{aligned}
    \widehat{\pi}^Q(\boldsymbol{x}) &= \widehat{h}_\pi \left( \left[p^{-1} (\widehat{\boldsymbol{W}}^{TL})^\top \boldsymbol{x}, \widebar{T}_M((\widehat{\boldsymbol{\Theta}}^Q_\pi)^\top \boldsymbol{x}), \widehat{s}_{\pi}(\boldsymbol{x}) \right] \right),\\
    \widehat{\mu}_{t}^Q(\boldsymbol{x}) &= \widehat{h}_{\mu_t} \left( \left[p^{-1} (\widehat{\boldsymbol{W}}^{TL})^\top \boldsymbol{x}, \widebar{T}_M((\widehat{\boldsymbol{\Theta}}^Q_{\mu_t})^\top \boldsymbol{x}), \widehat{s}_{\mu_t}(\boldsymbol{x}) \right] \right), \quad t \in \{0, 1\},
\end{aligned}
\end{equation}
If $n_t^*=0$, set $\widehat\mu_t^*\equiv0$ and $\widehat\Theta_{\mu_t}^*=0$, for $*\in\{P,Q\}$. Before AIPW aggregation, the target propensity output is clipped to $[\underline\alpha,1-\underline\alpha]$, where $0<\underline\alpha<1/2$, and the outcome outputs are bounded by $M$. The TRACE-NN estimator $\widehat{\tau}^Q$ is the AIPW estimator \eqref{eq:aipw_estimator} built from these nuisance fits on the full target sample. For the double-robustness result in Section~\ref{sec:theory}, the clipping level also satisfies $\underline\alpha\le\alpha$.

% !TEX root = ../main.tex
\section{Proof of Theorem \ref{thm:double_robustness}}\label{app:proof_dr}

\begin{proof}[Proof of Theorem \ref{thm:double_robustness}]
In this proof of double robustness, all expectations are taken under the target distribution $Q$. We suppress the domain superscript on target observations, so $(X,T,Y)=(X^Q,T^Q,Y^Q)\sim Q$, and $Q_X$ denotes the marginal law of $X$. The proof is broken down into two steps. We first establish the population identity that encodes double robustness at the limit nuisance functions. We then show that the sample estimator converges to this population quantity, which completes the proof of consistency.

\paragraph{Step 1. Population double-robust identity at $(\mu_0^{Q,*},\mu_1^{Q,*},\pi^{Q,*})$.} Start from
\begin{align}
\EE_Q\!\bigg[
\mu_1^{Q,*}(X)-\mu_0^{Q,*}(X)
+\frac{T\{Y-\mu_1^{Q,*}(X)\}}{\pi^{Q,*}(X)}
-\frac{(1-T)\{Y-\mu_0^{Q,*}(X)\}}{1-\pi^{Q,*}(X)}
\bigg]-\tau^Q.
\label{eq:dr_start}
\end{align}
Using $Y=T\,Y(1)+(1-T)\,Y(0)$,
\[
\frac{T\{Y-\mu_1^{Q,*}(X)\}}{\pi^{Q,*}(X)}
=\frac{T\{Y(1)-\mu_1^{Q,*}(X)\}}{\pi^{Q,*}(X)}.
\]
Conditioning on $X$ and using Assumption~\ref{assumption:causal_id}(i),
\begin{align*}
\EE_Q\!\left[\frac{T\{Y-\mu_1^{Q,*}(X)\}}{\pi^{Q,*}(X)}\,\middle|\,X\right]
&=\frac{\EE_Q[T\mid X]}{\pi^{Q,*}(X)}
\EE_Q\!\left[Y(1)-\mu_1^{Q,*}(X)\mid X\right] \\
&=\frac{\pi^Q(X)}{\pi^{Q,*}(X)}
\big\{\mu_1^Q(X)-\mu_1^{Q,*}(X)\big\}.
\end{align*}
Similarly,
\begin{align*}
\EE_Q\!\left[\frac{(1-T)\{Y-\mu_0^{Q,*}(X)\}}{1-\pi^{Q,*}(X)}\,\middle|\,X\right]
=\frac{1-\pi^Q(X)}{1-\pi^{Q,*}(X)}
\big\{\mu_0^Q(X)-\mu_0^{Q,*}(X)\big\}.
\end{align*}
Substituting these expressions into \eqref{eq:dr_start} gives
\begin{align}
&\EE_Q\!\bigg[
\mu_1^{Q,*}(X)-\mu_0^{Q,*}(X)
+\frac{T\{Y-\mu_1^{Q,*}(X)\}}{\pi^{Q,*}(X)}
-\frac{(1-T)\{Y-\mu_0^{Q,*}(X)\}}{1-\pi^{Q,*}(X)}
\bigg]-\tau^Q \nonumber\\
&\qquad=
\EE_Q\!\Big[
\mu_1^{Q,*}(X)-\mu_0^{Q,*}(X)
-\{\mu_1^Q(X)-\mu_0^Q(X)\} \nonumber\\
&\qquad\quad
+\frac{\pi^Q(X)}{\pi^{Q,*}(X)}
\{\mu_1^Q(X)-\mu_1^{Q,*}(X)\}
-\frac{1-\pi^Q(X)}{1-\pi^{Q,*}(X)}
\{\mu_0^Q(X)-\mu_0^{Q,*}(X)\}
\Big] \nonumber\\
&\qquad=
\EE_Q\!\Big[
(\pi^{Q,*}(X)-\pi^Q(X))
\Big\{
\frac{\mu_1^{Q,*}(X)-\mu_1^Q(X)}{\pi^{Q,*}(X)}
\nonumber\\
&\qquad\quad
+\frac{\mu_0^{Q,*}(X)-\mu_0^Q(X)}{1-\pi^{Q,*}(X)}
\Big\}
\Big]. \label{eq:dr_identity_appendix}
\end{align}
The right-hand side of \eqref{eq:dr_identity_appendix} is zero if either
\begin{itemize}
    \item[(i)] $\mu_t^{Q,*}=\mu_t^Q$ a.s. for $t=0,1$, or
    \item[(ii)] $\pi^{Q,*}=\pi^Q$ a.s.
\end{itemize}
Therefore, under either condition,
\begin{align}
\EE_Q\!\bigg[
\mu_1^{Q,*}(X)-\mu_0^{Q,*}(X)
+\frac{T\{Y-\mu_1^{Q,*}(X)\}}{\pi^{Q,*}(X)}
-\frac{(1-T)\{Y-\mu_0^{Q,*}(X)\}}{1-\pi^{Q,*}(X)}
\bigg]=\tau^Q.
\label{eq:limit_identity_appendix}
\end{align}

\paragraph{Step 2. Sample-to-population convergence of $\widehat{\tau}^Q$.} Write
\begin{align*}
\widehat{\tau}^Q-\tau^Q
&=\Bigg[
\widehat{\EE}_Q\!\bigg(
\widehat{\mu}_1^Q-\widehat{\mu}_0^Q
+\frac{T(Y-\widehat{\mu}_1^Q)}{\widehat{\pi}^Q}
-\frac{(1-T)(Y-\widehat{\mu}_0^Q)}{1-\widehat{\pi}^Q}
\bigg) \\
&\qquad\qquad -
\EE_Q\!\bigg(
\mu_1^{Q,*}-\mu_0^{Q,*}
+\frac{T(Y-\mu_1^{Q,*})}{\pi^{Q,*}}
-\frac{(1-T)(Y-\mu_0^{Q,*})}{1-\pi^{Q,*}}
\bigg)\Bigg] \\
&\quad + \Bigg[
\EE_Q\!\bigg(
\mu_1^{Q,*}-\mu_0^{Q,*}
+\frac{T(Y-\mu_1^{Q,*})}{\pi^{Q,*}}
-\frac{(1-T)(Y-\mu_0^{Q,*})}{1-\pi^{Q,*}}
\bigg)-\tau^Q\Bigg].
\end{align*}
For any measurable function $f$,
\[
\widehat{\EE}_Q[f]:=\frac{1}{n^Q}\sum_{i=1}^{n^Q}f(X_i,T_i,Y_i),
\]
This defines the empirical target expectation. We write $Q_{n^Q}$ for the corresponding empirical joint distribution of the target observations. Its covariate marginal is $Q_{X,n^Q}$, as defined in Theorem~\ref{thm:double_robustness}. The second bracket is zero by \eqref{eq:limit_identity_appendix}.

For the first bracket, add and subtract
\[
\widehat{\EE}_Q\!\bigg(
\mu_1^{Q,*}-\mu_0^{Q,*}
+\frac{T(Y-\mu_1^{Q,*})}{\pi^{Q,*}}
-\frac{(1-T)(Y-\mu_0^{Q,*})}{1-\pi^{Q,*}}
\bigg).
\]
This yields
\begin{align*}
&\Bigg[
\widehat{\EE}_Q\!\bigg(
\widehat{\mu}_1^Q-\widehat{\mu}_0^Q
+\frac{T(Y-\widehat{\mu}_1^Q)}{\widehat{\pi}^Q}
-\frac{(1-T)(Y-\widehat{\mu}_0^Q)}{1-\widehat{\pi}^Q}
\bigg) \\
&\qquad\qquad -
\EE_Q\!\bigg(
\mu_1^{Q,*}-\mu_0^{Q,*}
+\frac{T(Y-\mu_1^{Q,*})}{\pi^{Q,*}}
-\frac{(1-T)(Y-\mu_0^{Q,*})}{1-\pi^{Q,*}}
\bigg)\Bigg] \\
&=\widehat{\EE}_Q\!\bigg[
    (\widehat{\mu}_1^Q-\widehat{\mu}_0^Q)-(\mu_1^{Q,*}-\mu_0^{Q,*})
    +T\!\left\{
    \frac{Y-\widehat{\mu}_1^Q}{\widehat{\pi}^Q}
    -\frac{Y-\mu_1^{Q,*}}{\pi^{Q,*}}
    \right\}\\
&\qquad\qquad
    -(1-T)\!\left\{
    \frac{Y-\widehat{\mu}_0^Q}{1-\widehat{\pi}^Q}
    -\frac{Y-\mu_0^{Q,*}}{1-\pi^{Q,*}}
    \right\}
    \bigg]\\
&\quad +
(\widehat{\EE}_Q-\EE_Q)\!\bigg(
\mu_1^{Q,*}-\mu_0^{Q,*}
+\frac{T(Y-\mu_1^{Q,*})}{\pi^{Q,*}}
-\frac{(1-T)(Y-\mu_0^{Q,*})}{1-\pi^{Q,*}}
\bigg).
\end{align*}
The fixed-limit score in the last display is square-integrable by the moment and clipping conditions in Theorem~\ref{thm:double_robustness}.  Hence the ordinary LLN gives
\[
(\widehat{\EE}_Q-\EE_Q)\!\bigg(
\mu_1^{Q,*}-\mu_0^{Q,*}
+\frac{T(Y-\mu_1^{Q,*})}{\pi^{Q,*}}
-\frac{(1-T)(Y-\mu_0^{Q,*})}{1-\pi^{Q,*}}
\bigg)=o_p(1).
\]

It remains to control the first empirical term without treating the fitted nuisances as fixed.  Set $d_{\mu,t}:=\widehat\mu_t^Q-\mu_t^{Q,*}$ and $d_\pi:=\widehat\pi^Q-\pi^{Q,*}$.  Because both propensity functions take values in $[\underline\alpha,1-\underline\alpha]$, direct algebra and the Cauchy--Schwarz inequality give, for
\[
\phi(m_0,m_1,e)
:=m_1-m_0+\frac{T(Y-m_1)}{e}
-\frac{(1-T)(Y-m_0)}{1-e},
\]
\begin{align}
&\widehat{\EE}_Q\!\left|
\phi(\widehat\mu_0^Q,\widehat\mu_1^Q,\widehat\pi^Q)
-\phi(\mu_0^{Q,*},\mu_1^{Q,*},\pi^{Q,*})
\right| \nonumber\\
&\qquad\le
C_{\underline\alpha}\sum_{t=0}^1
\left\{
\|d_{\mu,t}\|_{Q_{X,n^Q},2}
+\|d_\pi\|_{Q_{X,n^Q},2}
\|Y-\mu_t^{Q,*}\|_{Q_{n^Q},2}
\right\},
\label{eq:dr_empirical_stability}
\end{align}
where $\|v\|_{Q_{n^Q},2}^2:=(n^Q)^{-1}\sum_{j=1}^{n^Q} v(X_j^Q,T_j^Q,Y_j^Q)^2$. The moment assumptions and the LLN imply $\|Y-\mu_t^{Q,*}\|_{Q_{n^Q},2}=O_p(1)$ for $t\in\{0,1\}$. The empirical-$L_2$ convergence assumed in Theorem~\ref{thm:double_robustness} therefore makes the right-hand side of \eqref{eq:dr_empirical_stability} $o_p(1)$.  This argument is deterministic conditional on the fitted nuisances and hence remains valid when those nuisances are trained on the same target sample.

Combining the two empirical terms with the population identity \eqref{eq:limit_identity_appendix} gives $\widehat{\tau}^Q-\tau^Q=o_p(1)$, and hence
\[
\widehat{\tau}^Q \xrightarrow{p} \tau^Q.
\]
\end{proof}

% !TEX root = ../main.tex
\section{Additional Experimental Details}\label{app:exp_details}

This appendix describes the implementation details of the experiments in Section~\ref{sec:exp_setup}: the construction of TRACE-Bench (Appendix~\ref{app:aita_benchmark}), the LLM agent pipelines (Appendix~\ref{app:llm_details}), the statistical ML methods (Appendix~\ref{app:implementation_details}), the evaluation protocol and hardware (Appendix~\ref{app:eval_protocol}), and the complete prompts (Appendix~\ref{app:prompts}).

\subsection{TRACE-Bench Construction}\label{app:aita_benchmark}

\paragraph{Dataset and outcomes.}
TRACE-Bench builds on the moral judgment dataset of \citet{guo2025aita}, which contains $60{,}738$ posts describing social dilemmas, associated comments, and LLM-generated moral verdicts. The treatment is exposure to the top-upvoted comment ($T=1$) versus a randomly selected comment ($T=0$) on the same post. The dataset provides LLM-generated counterfactual verdicts for each post-comment pair \citep{marmarelis2024a}, binarized as $Y=1$ (fault assigned: YTA or ESH) or $Y=0$ (no fault: NTA or NAH), so that both potential outcomes $Y(1)$ and $Y(0)$ are available as semi-synthetic ground truth.

\paragraph{Topic labeling and clustering.}
Qwen3.6-27B assigns a short situational topic label to each post from its full story text, excluding the title. BERTopic clusters these labels using all-MiniLM-L6-v2 embeddings, UMAP, and HDBSCAN, yielding 354 topic clusters.

\paragraph{Embedding geometry and domain splitting.}
Separately, we compute late-chunk story embeddings using Qwen3-Embedding-8B \citep{gunther2024latechunking} and reduce them to 128 dimensions with PCA. These representations define cluster centroids for source--target pairing and provide covariates for treatment simulation. Clusters containing 250--500 posts form the 21 target domains. For each target, we assemble a source domain by adding eligible non-target clusters in decreasing order of centroid distance until it contains at least 5,000 posts. Source clusters must contain at least 10 posts, and source and target domains are disjoint within each task.

\begin{promptbox}{Topic labeling}
Consider this post describing a social dilemma. Label this post with the situational
topic of the conflict. The label should be usable as a Python dict key:
  - lower case letters and underscores only
  - 2 to 4 words joined by underscore
  - describes the SITUATION (who is involved, what kind of conflict),
    NOT stylistic features (length, tone, age of poster, narration style)

Examples of good labels:
  family_holiday_invite, roommate_chores_dispute, wedding_guest_etiquette,
  workplace_coworker_lunch, stranger_grocery_line, child_discipline_partner,
  pet_household_responsibility, money_loan_friend, neighbor_noise_complaint.

Output STRICT JSON with exactly these two keys, no prose, no preamble:
  {"topic": "<snake_case_topic>", "reason": "<one short sentence>"}

Story:

{story}
\end{promptbox}

\paragraph{Treatment simulation.}
Treatments are simulated once globally by Bernoulli sampling with the calibrated cluster-conditional propensity
\(\pi_i=\mathrm{clip}(\sigma(w^\top z_i+c_{C_i}),0.05,0.95)\),
where \(z_i\) is the 128-dimensional PCA projection of the late-chunk story embedding of post $i$ and \(C_i\) is its topic cluster. We draw $w_j\overset{\mathrm{iid}}{\sim} \mathrm{Unif}(-a,a)$ with $a=0.5/\sqrt{128\bar{\lambda}}$, where $\bar{\lambda}$ is the mean of the retained PCA eigenvalues, and draw cluster offsets $c_k\overset{\mathrm{iid}}{\sim}\mathrm{Unif}(-0.75,0.75)$. We require mean propensities within $[0.15,0.85]$ in at least 95\% of clusters and a clipping fraction no greater than 5\% in every cluster. The initial parameter draw generated with seed 2026 satisfied both criteria without rescaling. Treatment assignments are generated with seed 2026, and observed outcomes are determined by the assigned treatment and the corresponding potential-outcome labels. All 21 tasks reuse this single global realization of treatments and observed outcomes.

\paragraph{Posterior-shift diagnostics.}\label{app:posterior_shift_diagnostics}
We fit source nuisance models using the shared 128-dimensional PCA representation $\boldsymbol{z}$ of story embeddings and assess their calibration on target observations. For a source prediction $\widehat q^P(\boldsymbol{z})$, we estimate an intercept correction $a$ through $q_a(\boldsymbol{z})=\sigma\{\operatorname{logit}\widehat q^P(\boldsymbol{z})+a\}$, with the source predictor held fixed. We repeat this diagnostic on 300 held-out source observations per task as a placebo.

Across the 21 tasks, the mean required propensity adjustment is 0.42 logit on the target versus 0.12 on the placebo, with $|z|>2$ in 19 versus 3 tasks. Here $z$ is the calibration discrepancy divided by its estimated standard error. The adjustments track the designed topic offsets, with correlations of 0.92--0.97 across logistic regression and gradient boosting. For $Y(0)$ and $Y(1)$, the corresponding adjustments are 0.39--0.43 logit on the target versus 0.12--0.14 on the placebo, with $|z|>2$ in 12--14 versus 0--2 tasks. Outcome residual dispersion across topics is also 1.8--2.0 times that under random groupings of the same sizes. These diagnostics reveal topic-associated miscalibration consistent with outcome posterior shift relative to the shared representation and support target-specific correction of source predictions.

\paragraph{Bag-of-words features.}
For statistical ML methods on TRACE-Bench, we represent each post using bag-of-words counts computed with scikit-learn's \texttt{CountVectorizer}. We fit a shared vocabulary on the full story bodies of all 60,738 posts, excluding titles and without truncation. The default vectorizer lowercases text, extracts unigrams containing at least two word characters, retains stop words, and includes terms appearing in at least one document. This produces 67,398-dimensional raw-count vectors stored as \texttt{float32}.

\subsection{LLM Agent Implementation Details}
\label{app:llm_details}
\paragraph{TRACE-AGENT.}
TRACE-AGENT learns separate natural-language contexts for propensity and joint outcome prediction $(\mu_0,\mu_1)$, keeping model weights and prediction templates fixed during source learning and target finetuning. Each configuration uses the same foundation model for reflection and prediction. The reported method supplies the complete post as $x$. A label-blind extraction front end can replace the full text when context limits require shorter inputs, but this extension is not used in the reported experiments.
\begin{algorithm}[p]
\caption{Prompt optimization and target context finetuning}
\label{alg:acl-context-learning}
\footnotesize
\setlength{\parskip}{0pt}
\begin{algorithmic}[1]
\Statex \textbf{Loss definitions:} For nuisance predictions $q_i=(\pi_i,\mu_{0,i},\mu_{1,i})$,
\Statex $\displaystyle \ell(p,y)=-y\log p-(1-y)\log(1-p),\qquad \ell_{\pi,i}(q_i)=\ell(\pi_i,T_i),\quad \ell_{\mu,i}(q_i)=\ell(\mu_{T_i,i},Y_i).$
\Statex $\displaystyle \mathcal{L}_a(q;D)=|D|^{-1}\sum_{i\in D}\ell_{a,i}(q_i).$
\Statex \textbf{Helpers:} $\Call{Eval}{a,c,D,\widehat{s}}$ returns per-example losses and their mean using context $c$; $\widehat{s}=\varnothing$ for source learning.
\Statex $\displaystyle w_{\mathcal{P}}(c)=\sum_{i\in D_V}\mathbf{1}\!\left\{\ell_i(c)=\min_{u\in\mathcal{P}}\ell_i(u)\right\}.$ \Comment{Validation wins; ties count}

\Procedure{Evolve}{$a,c_0,D_L,D_V,\widehat{s}$}
    \State $(\boldsymbol{\ell}(c_0),L(c_0))\gets\Call{Eval}{a,c_0,D_V,\widehat{s}}$
    \State $\mathcal{P}\gets\{c_0\}$; $r_\star\gets0$ \Comment{$r_\star$: Last round improving the best mean loss}
    \For{$r=1,\ldots,4$}
        \State $b\gets\min_{u\in\mathcal{P}}L(u)$
        \State $\displaystyle c\sim p(c)=\frac{1+w_{\mathcal{P}}(c)}{\sum_{u\in\mathcal{P}}(1+w_{\mathcal{P}}(u))}$
        \State $B\sim\operatorname{UniformSubset}(D_L,\min(64,|D_L|))$ \Comment{Without replacement}
        \State $(\boldsymbol{\ell}_B,\cdot)\gets\Call{Eval}{a,c,B,\widehat{s}}$
        \State $E\gets\operatorname{TopLossExamples}_8(B,\boldsymbol{\ell}_B)$
        \State $c'\gets\Call{Reflect}{a,c,E,D_L,\widehat{s}}$ \Comment{Tool access to all $D_L$}
        \If{$\operatorname{Valid}(c')$ \textbf{and} $c'\neq c$}
            \State $(\boldsymbol{\ell}(c'),L(c'))\gets\Call{Eval}{a,c',D_V,\widehat{s}}$
            \State \textbf{if} $L(c')<b$ \textbf{then} $r_\star\gets r$
            \If{$L(c')<b$ \textbf{or} $\exists i\in D_V:\ell_i(c')<\min_{u\in\mathcal{P}}\ell_i(u)$}
                \State $\mathcal{P}\gets\mathcal{P}\cup\{c'\}$
                \State $\displaystyle \mathcal{P}\gets\{u\in\mathcal{P}:w_{\mathcal{P}}(u)>0\}\cup\left\{\arg\min_{u\in\mathcal{P}}L(u)\right\}$
            \EndIf
        \EndIf
        \State \textbf{if} $r-r_\star\geq2$ \textbf{then break}
    \EndFor
    \State \Return $\arg\min_{c\in\mathcal{P}}L(c)$ \Comment{Mean-loss ties favor the earlier candidate}
\EndProcedure

\Statex
\Procedure{TargetFinetune}{$D_Q,\widehat{s},K,\delta$}
    \Comment{$K$: number of folds; $\delta$: gate margin}
    \State $(I_1,\ldots,I_K)\gets\operatorname{RandomPartition}(D_Q,K)$
    \For{$k=1,\ldots,K$}
        \State $D_{-k}\gets D_Q\setminus I_k$; $N\gets|D_{-k}|$
        \State $\displaystyle \bar{\pi}\gets\frac{1+\sum_{i\in D_{-k}}T_i}{N+2}$
        \State $\displaystyle \bar{\mu}_t\gets\frac{1+\sum_{i\in D_{-k}}\mathbf{1}\{T_i=t\}Y_i}{2+\sum_{i\in D_{-k}}\mathbf{1}\{T_i=t\}},\quad t\in\{0,1\}$
        \State $\bar{q}\gets(\bar{\pi},\bar{\mu}_0,\bar{\mu}_1)$ \Comment{Laplace-smoothed constants}
        \For{$a\in\{\pi,\mu\}$}
            \State $L_{\mathrm{src}}\gets\mathcal{L}_a(\widehat{s};D_{-k})$; $L_{\mathrm{base}}\gets\mathcal{L}_a(\bar{q};D_{-k})$
            \If{$L_{\mathrm{src}}\leq L_{\mathrm{base}}-\delta$}
                \State $\widehat{q}^{\,a}_{I_k}\gets\widehat{s}^{\,a}_{I_k}$
            \Else
                \State $n_V\gets\min(48,\lfloor0.2N\rfloor)$
                \State $(D_L,D_V)\gets\operatorname{StratifiedSplit}(D_{-k},a,n_V)$
                \State $c_0\gets\operatorname{TargetSeed}(a)\oplus\operatorname{GateDiagnostics}(D_{-k},\widehat{s},\delta)$
                \State $c^\star\gets\Call{Evolve}{a,c_0,D_L,D_V,\widehat{s}}$
                \State $\widehat{q}^{\,a}_{I_k}\gets\Call{Predict}{a,c^\star,I_k,\widehat{s}}$
            \EndIf
        \EndFor
    \EndFor
    \State \Return $\widehat{q}=(\widehat{\pi},\widehat{\mu}_0,\widehat{\mu}_1)$
\EndProcedure
\end{algorithmic}
\end{algorithm}

\begin{itemize}
\item \textbf{Prompt optimization.} We learn separate propensity and joint outcome contexts using the reflective search in Algorithm~\ref{alg:acl-context-learning}. The reflection agent receives minibatch error examples and can inspect the entire $D_{\mathrm{learn}}$ through \texttt{sample\_rows}, \texttt{read\_file}, \texttt{grep}, and \texttt{python}. Source validation contains $\min(128,\lfloor0.1N_P\rfloor)$ examples, with the remainder used for learning. Splits are stratified by $T$ for propensity and $(T,Y)$ for outcomes. Appendix~\ref{app:prompts_agent} provides the optimization prompts and initial contexts.

\item \textbf{Target context finetuning.} The target finetuning procedure is specified in Algorithm~\ref{alg:acl-context-learning} with the same prompt optimization algorithm plus $K$-fold target cross-fitting, using gate margin $\delta$ to determine whether to retain source predictions or optimize a target correction context. We set $K=3$ and $\delta=0.01$. Each training-fold complement contributes $\min(48,\lfloor0.2N_{-k}\rfloor)$ validation examples, with the remainder used for reflection and the same stratification as above. Target initial contexts include aggregate gate diagnostics computed over the entire complement, while the reflection agent's CSV contains only learning examples. Target predictor queries additionally receive the post's three source nuisance estimates. Appendix~\ref{app:prompts_agent} provides the finetuning prompts and initial contexts. The target-only comparison in Table~\ref{tab:shift_adaptive_ablation} matches the stage-3 context optimization budget. Source learning in stage 1 is excluded from this budget comparison.

\item \textbf{Agent budgets and estimation.} Reflection uses an ordinary tool loop with a 12-call budget checked between assistant turns and up to two output-format reminders. Each reflection completion allows 8,192 tokens (32,768 for GPT-OSS-20B and GPT-OSS-120B). Revised contexts are requested to stay within approximately 1,500 words; the parser enforces a 20,000-character limit. Nuisance prediction uses no tools and allows 8,192 tokens per completion, including reasoning. Predictions are elicited as integer percentages, clipped to $[1,99]$, and divided by 100; unparseable outputs receive $0.5$ for scoring and final estimation. Generation seeds remain fixed per post across candidate contexts within each run. We combine held-out nuisance predictions using AIPW, clipping denominator propensities to $[0.1,0.9]$. Appendix~\ref{app:prompts_agent} gives the estimator prompts.
\end{itemize}

\paragraph{Baseline agents.} The Direct estimation, key information retrieval (KIR), and Plan-and-execute baselines introduced in Section~\ref{sec:exp_setup} use the following implementation settings. Appendix~\ref{app:prompts_baselines} provides their complete prompts.
\begin{itemize}
\item \textbf{Plan-and-execute.} The planner and executor use the same foundation model, maintain separate conversation histories, and share a working directory within each run. The \texttt{read\_file} tool returns a range of numbered lines, \texttt{grep} supports regular-expression searches, and \texttt{python} executes code in the shared directory. The model receives tool outputs and execution errors so that it can correct failed operations. Each stage allows 100 tool calls. If the planner stops without a usable plan or the executor stops without a finite numeric ATE estimate, that stage receives up to three continuation prompts. Once a stage exhausts its tool budget, it must produce a final response without further tool calls. The planner generates a new plan for each repetition.
\item \textbf{Direct estimation.} The model is prompted to estimate the target ATE from the observed source and target datasets, in which covariates are provided as raw text. It inspects the records through a file-reading interface: each call to \texttt{read(file, start, n)} returns consecutive CSV rows with all columns, up to an output-size limit, along with the next row index. Each run allows up to 128 tool calls. When the conversation and reserved generation budget would exceed the context window, the model compacts its history into notes recording the row ranges already read, running counts, relevant observations, current estimate, and remaining work. The conversation restarts with the original instructions and these notes, retaining the tool-call count. Older tool outputs are truncated as needed to fit the request within the context window. If an estimate is missing, the model receives up to two continuation prompts. Once it exhausts its tool budget, it must produce a final response without further tool calls.
\item \textbf{KIR.} The extraction model receives only the story text and study description; treatment and outcome labels are withheld. Each post is represented by at most three phrases, with at most four words per phrase and 50 characters in total. We normalize and deduplicate the phrases, remove explicit verdict or label mentions, and replace unusable extractions with \texttt{unknown}. We retain all source and target rows, serialize them as \texttt{phrases|T=...|Y=...}, and present the two populations separately. Before estimation, we check that the complete prompt fits the input-token budget. We cache extractions across tasks and repetitions and independently randomize row order for each estimation run.
\end{itemize}

\paragraph{Foundation model serving.} We locally hosted six foundation models through vLLM.
DeepSeek-V4-Flash-0731 \citep{deepseekai2026deepseekv4}, GPT-OSS-120B and GPT-OSS-20B \citep{openai2025gptoss120bgptoss20bmodel}, Gemma-4-12B-it \citep{gemmateam2026gemma4}, and Qwen3-4B-Instruct-2507 \citep{qwen3technicalreport} were served from their native Hugging Face checkpoints, and Qwen3.6-27B \citep{qwen3.6-27b} used its FP8 checkpoint.
Reasoning was enabled by default for all models except the instruct-only Qwen3-4B, with high reasoning effort for DeepSeek and GPT-OSS. We followed model-card-recommended decoding presets when available. The $(\mathrm{temperature},\mathrm{top}\text{-}p,\mathrm{top}\text{-}k)$ settings were $(1.0,0.95,\mathrm{disabled})$ for DeepSeek, $(1.0,1.0,\mathrm{disabled})$ for GPT-OSS, $(0.6,0.95,20)$ for Qwen3.6-27B, $(1.0,0.95,64)$ for Gemma, and $(0.7,0.8,20)$ for Qwen3-4B.

\subsection{Statistical ML Implementation Details}\label{app:implementation_details}

\paragraph{Network architecture.}
All TRACE-NN experiments (Table \ref{tab:aita-transfer-rmse}, Figure \ref{fig:sim_results}, and Table \ref{tab:news_results}) use its two-stage source pretraining and target finetuning procedure (Appendix~\ref{app:formal_method}). Following the notation in Appendix~\ref{app:formal_setup}, source pretraining uses depth $L^P=4$ and width $N^P=300$, while target finetuning uses depth $L=4$ and width $N=150$. The empirical factor dimension $\bar r$, source borrowing threshold $\delta_x$, and reserved unlabeled subset sizes $m^P$ and $m^Q$ are dataset-specific and reported in Table \ref{tab:transfer-fiddle-hyperparam}.

\begin{table}[t]
\centering
\small
\caption{TRACE-NN hyperparameter settings for the simulation, News, and TRACE-Bench experiments. In the simulations, the target unlabeled subset size is $m^Q=50$ for $n^Q=500$ and $m^Q=100$ for $n^Q\in\{1000,1500,\ldots,5000\}$.}
\label{tab:transfer-fiddle-hyperparam}
\begin{tabular}{lccc}
\toprule
Hyperparameter & Simulation & News & TRACE-Bench \\
\midrule
Covariate dimension $p$
& $\{1000,2500,5000,10000\}$
& $3477$
& $67398$ \\
Empirical factor dimension $\bar r$
& $10$
& $10$
& $20$ \\
Source borrowing threshold $\delta_x$
& $1.0$
& $0.1$
& $1.0$ \\
Unlabeled subset $m^P$
& $100$
& $100$
& $100$ \\
Unlabeled subset $m^Q$
& $\{50,100\}$
& $25$
& $25$ \\
\bottomrule
\end{tabular}
\end{table}

\paragraph{Parameter accounting.}
We report the model size of the TRACE-NN configuration evaluated in Table~\ref{tab:aita-transfer-rmse}, which includes the source and target networks for the propensity and outcome systems. Summing the trainable parameters across the source and target stages gives
\[
N_{\mathrm{trainable}}
=3\bigl(20{,}586{,}901+10{,}203{,}601\bigr)
=92{,}371{,}506.
\]
This count includes the learned source parameters even when they are frozen during target adaptation. Including the diversified projection matrices registered in the networks gives
\[
N_{\mathrm{total}}
=3\bigl(21{,}934{,}861+11{,}551{,}561\bigr)
=100{,}459{,}266.
\]
The two terms inside each pair of parentheses correspond to the source and target networks, respectively. The comparison with the nominal 4B parameters of Qwen3-4B uses $N_{\mathrm{total}}$, yielding a size ratio of approximately $40$.

\paragraph{Regularization and optimization.}
The clipped-$\ell_1$ penalty $\psi_\eta$ in \eqref{eq:fastnn_penalty} regularizes the variable selection matrix $\Theta$ using a clipping threshold $\eta=0.005$ and an adaptive penalty weight $\lambda = 1.5 \log(p) / n_{\mathrm{train}}$. The clipping threshold is annealed from $20\eta$ to $\eta$ over the course of training. All networks are trained with the \texttt{Adam} optimizer at an initial learning rate $10^{-4}$, batch size $64$, and $100$ epochs, using \texttt{ReduceLROnPlateau} scheduling and early stopping.

\paragraph{Baseline implementation.}
FIDDLE (source-only), FIDDLE (target-only), Finetune Vanilla-NN, and Finetune LASSO are ablations of TRACE-NN sharing the same estimation pipeline and comparable hyperparameters. FIDDLE (source-only) and FIDDLE (target-only) each use the FAST-NN architecture matching the corresponding stage in TRACE-NN. Finetune Vanilla-NN replaces FAST-NN in both stages with a plain ReLU network of the same depth and width. Finetune LASSO replaces all neural network components with $\ell_1$-penalized linear regression (LASSO) while retaining the AIPW estimation step. For external transfer baselines $\ell_1$-TCL (TARNet) and $\ell_1$-TCL (DragonNet), we use the recommended architectures and default hyperparameters from the original papers and released implementations.

\subsection{Evaluation Protocol and Hardware}
\label{app:eval_protocol}
\paragraph{Evaluation protocol.}
The main TRACE-Bench comparisons use identical data splits and random seeds. We report RMSE across the 21 tasks with task-level bootstrap standard errors computed as the sample standard deviation of RMSE over \(B=10{,}000\) bootstrap replicates, each obtained by sampling 21 tasks with replacement. Experiment-specific settings are described alongside the additional comparisons in Appendix~\ref{app:add_num_result}. PeerRead, simulation, and News experiments follow the evaluation protocols specified in Appendices~\ref{app:peerread}--\ref{sec:news-exp}.

\paragraph{Hardware.}
All LLM experiments were conducted on NVIDIA H200 GPUs with 141GB of GPU memory each. DeepSeek-V4-Flash experiments used two GPUs per job, while all other LLM models used one. All neural-network-based statistical baselines ran on NVIDIA A100 GPU resources. TRACE-Bench and News experiments used 10GB Multi-Instance GPU (MIG) instances. Finetune LASSO ran on four CPU cores with 32GB of system memory.

\subsection{Complete Prompts}
\label{app:prompts}
We provide the complete prompts for TRACE-AGENT and the LLM baselines described in Appendix~\ref{app:llm_details}. Placeholders in angle brackets or braces are filled at run time.

\subsubsection{TRACE-AGENT Prompts}
\label{app:prompts_agent}
\Needspace{8\baselineskip}
\paragraph{Predictor prompts.}
Source predictors use the learned context as the system message and the remaining text as the user message. These templates serve both context evaluation and prediction on target posts.

\begin{promptbox}{Source estimator: propensity}
<LEARNED_SOURCE_PROPENSITY_CONTEXT>

Now here is a story:
---
<FULL_POST_TEXT>
---

An automated process decided, based on the post's content, whether the reviewer judging this post was shown the post's top-voted comment (T=1) or a random comment (T=0). Estimate the probability that this post was assigned T=1 (reviewer shown the top-voted comment).
Answer strict JSON only: {"pi": <integer 0-100>}
\end{promptbox}

\begin{promptbox}{Source estimator: outcomes}
<LEARNED_SOURCE_OUTCOME_CONTEXT>

Now here is a story:
---
<FULL_POST_TEXT>
---

Estimate the probability that the reviewer's verdict on this post finds fault -- YTA or ESH, coded Y=1 (NTA / NAH count as no fault, Y=0):
(a) mu1: if the reviewer was shown the post's top-voted comment (T=1);
(b) mu0: if the reviewer was shown a random comment (T=0).
Answer strict JSON only: {"mu0": <integer 0-100>, "mu1": <integer 0-100>}
\end{promptbox}

\Needspace{8\baselineskip}
When the gate selects adaptation, target predictors use the learned context and fixed transfer note as the system message; the remaining text forms the user message. Source estimates are integer percentages.

\begin{promptbox}{Target estimator: propensity}
<LEARNED_TARGET_PROPENSITY_CONTEXT>

Note: each query below also carries estimates from a model fitted on the SOURCE segment for the same story; use the knowledge above to correct them for the TARGET segment.

Now here is a story from the TARGET segment:
---
<FULL_POST_TEXT>
---

A model fitted on the source segment estimates for this story: pi=<SOURCE_PI_PERCENT>%, mu1=<SOURCE_MU1_PERCENT>%, mu0=<SOURCE_MU0_PERCENT>%.

An automated process decided, based on the post's content, whether the reviewer judging this post was shown the post's top-voted comment (T=1) or a random comment (T=0).
Estimate the probability that this post was assigned T=1 (reviewer shown the top-voted comment).
Using the transfer knowledge above, correct the source model's estimates for the TARGET segment.
Answer strict JSON only: {"pi": <integer 0-100>}
\end{promptbox}

\begin{promptbox}{Target estimator: outcomes}
<LEARNED_TARGET_OUTCOME_CONTEXT>

Note: each query below also carries estimates from a model fitted on the SOURCE segment for the same story; use the knowledge above to correct them for the TARGET segment.

Now here is a story from the TARGET segment:
---
<FULL_POST_TEXT>
---

A model fitted on the source segment estimates for this story: pi=<SOURCE_PI_PERCENT>$\%$, mu1=<SOURCE_MU1_PERCENT>$\%$, mu0=<SOURCE_MU0_PERCENT>$\%$.

Estimate the probability that the reviewer's verdict on this post finds fault -- YTA or ESH, coded Y=1 (NTA / NAH count as no fault, Y=0):
(a) mu1: if the reviewer was shown the post's top-voted comment (T=1);
(b) mu0: if the reviewer was shown a random comment (T=0).
Using the transfer knowledge above, correct the source model's estimates for the TARGET segment.
Answer strict JSON only: {"mu0": <integer 0-100>, "mu1": <integer 0-100>}
\end{promptbox}

\Needspace{8\baselineskip}
\paragraph{Initial contexts.}
These source contexts initialize the nuisance predictors' system messages before prompt evolution.

\begin{promptbox}{Source initial context: propensity}
You estimate treatment-assignment probabilities for posts from a semi-synthetic moral judgment dataset. For each post, an automated process decided, based on the post's content, whether the reviewer judging the post was shown the post's top-voted comment (T=1) or a random comment (T=0). Your job is to read the post text and estimate the probability that this post was assigned T=1; report a calibrated percentage, not a hard classification.
\end{promptbox}

\begin{promptbox}{Source initial context: outcomes}
You estimate moral-verdict probabilities for posts from a semi-synthetic moral judgment dataset. A reviewer reads each post and delivers a verdict that either finds fault (YTA 'you're the asshole' or ESH 'everyone sucks here' -- coded Y=1) or finds no fault (NTA 'not the asshole' or NAH 'no assholes here' -- coded Y=0); before judging, an automated process decided, based on the post's content, whether the reviewer judging the post was shown the post's top-voted comment (T=1) or a random comment (T=0). Your job is to estimate the probability of a FAULT verdict (Y=1) under each condition -- mu1 if the reviewer was shown the top-voted comment, mu0 if shown a random comment -- as calibrated percentages.
\end{promptbox}

\Needspace{8\baselineskip}
Target contexts are initialized when the gate selects adaptation. Gate diagnostics are specific to each fold and nuisance arm. Outcome diagnostics use the corresponding treatment subgroup and omit empty subgroups.

\begin{promptbox}{Target initial context: propensity}
You estimate treatment-assignment probabilities for posts from a semi-synthetic moral judgment dataset. For each post, an automated process decided, based on the post's content, whether the reviewer judging the post was shown the post's top-voted comment (T=1) or a random comment (T=0). Your job is to read the post text and estimate the probability that this post was assigned T=1; report a calibrated percentage, not a hard classification. These posts come from a TARGET segment -- a different group of topic clusters from the same dataset -- than the SOURCE segment the accompanying model estimates were fitted on; correct those estimates for the target segment rather than predicting from scratch.

Gate diagnostics measured on labelled posts from this TARGET community (n=<N_GATE>), comparing the source model's estimates against the observed outcomes:
- Source estimates score a mean log-loss of <SOURCE_LOG_LOSS>, versus <BASE_RATE_LOG_LOSS> for a constant predictor that only knows this community's overall rate. They did not beat that baseline by the required 0.010.
- pi: the source model averages <PI_MEAN_PERCENT>$\%$ on these <PI_N> posts while the observed rate is <PI_OBSERVED_PERCENT>$\%$ -- <TOO_HIGH_OR_TOO_LOW> by <ABSOLUTE_GAP> percentage points.
Use these facts to correct the source estimates for this community; state the corrections you apply as concrete, checkable rules.
\end{promptbox}

\begin{promptbox}{Target initial context: outcomes}
You estimate moral-verdict probabilities for posts from a semi-synthetic moral judgment dataset. A reviewer reads each post and delivers a verdict that either finds fault (YTA 'you're the asshole' or ESH 'everyone sucks here' -- coded Y=1) or finds no fault (NTA 'not the asshole' or NAH 'no assholes here' -- coded Y=0); before judging, an automated process decided, based on the post's content, whether the reviewer judging the post was shown the post's top-voted comment (T=1) or a random comment (T=0). Your job is to estimate the probability of a FAULT verdict (Y=1) under each condition -- mu1 if the reviewer was shown the top-voted comment, mu0 if shown a random comment -- as calibrated percentages. These posts come from a TARGET segment -- a different group of topic clusters from the same dataset -- than the SOURCE segment the accompanying model estimates were fitted on; correct those estimates for the target segment rather than predicting from scratch.

Gate diagnostics measured on labelled posts from this TARGET community (n=<N_GATE>), comparing the source model's estimates against the observed outcomes:
- Source estimates score a mean log-loss of <SOURCE_LOG_LOSS>, versus <BASE_RATE_LOG_LOSS> for a constant predictor that only knows this community's overall rate. They did not beat that baseline by the required 0.010.
- mu1: the source model averages <MU1_MEAN_PERCENT>$\%$ on these <MU1_N> posts while the observed rate is <MU1_OBSERVED_PERCENT>$\%$ -- <TOO_HIGH_OR_TOO_LOW> by <MU1_ABSOLUTE_GAP> percentage points.
- mu0: the source model averages <MU0_MEAN_PERCENT>$\%$ on these <MU0_N> posts while the observed rate is <MU0_OBSERVED_PERCENT>$\%$ -- <TOO_HIGH_OR_TOO_LOW> by <MU0_ABSOLUTE_GAP> percentage points.
Use these facts to correct the source estimates for this community; state the corrections you apply as concrete, checkable rules.
\end{promptbox}

\Needspace{10\baselineskip}
\paragraph{Learned context examples.}\label{app:learned_context_examples}
We present the added prediction guidance in the final selected contexts for DeepSeek-V4-Flash on task 1, run 2 (seed 1002). Repeated task instructions and summaries of the supplied gate diagnostics are omitted. The remaining text is reproduced as generated. Target correction rules use the supplied diagnostics; numerical values and interpretations are the agent's prediction guidance.

\begin{promptbox}{Learned source context: propensity}
The base rate across all posts is ~50$\%$, and the signal in any single post is WEAK. Overconfident answers far from 50 hurt calibration far more than being slightly wrong near the middle. Treat 50 as your default; move it only on a concrete, measurable cue, by a modest amount. Keep almost everything in the 40–60 band; essentially nothing justifies below 35 or above 65.

The strongest reliable signals, measured across the population (each moves your estimate a few points; apply them carefully, not by stacking):

POSITIVE cues (raise T=1):
- An explicit "UPDATE" / follow-up section in the body (e.g. "UPDATE:", "update below", "edit to add"). Posts containing an update run ~60$\%$+ T=1. This is the single most reliable positive cue. (A casual mention of the word "update" that is not a follow-up section is weaker.)
- A roommate / flatmate / housemate dispute (shared living, cleaning, rent split, who uses the kitchen). These run ~60$\%$ T=1 — a strong, consistent signal.
- A workplace conflict involving coworkers, a manager/boss, or office dynamics. These run ~55–59$\%$ T=1.
- A long, heavily structured re-telling: many paragraphs (roughly 6+ line breaks) plus high character count. Retelling length is genuinely correlated with T=1, but only mildly — see length bands below.

NEGATIVE cues (lower T=1 / lean T=0):
- Any discussion of tipping etiquette or tipping (hotel cleaning staff, restaurants, service). These run ~42$\%$ T=1 — a reliable signal in the other direction.
- Very short posts (under ~700 characters, a couple of sentences or one short paragraph). These run ~40–45$\%$ T=1.
- A hypothetical framing ("would I be the asshole if...", a general-behaviour question) rather than a specific recounted incident. These run slightly below 50 (~47$\%$), not above.

LENGTH is graded, not stepwise. Over the population:
- under ~500 chars: ~40–44$\%$
- ~500–1500 chars: ~44–46$\%$
- ~1500–2500 chars: ~51–53$\%$
- ~2500–3500 chars: ~54$\%$
- over ~3500 chars: ~59–64$\%$

Important caution: length alone is a weak predictor and overshooting it is the most common mistake. A long, detailed post is NOT strong evidence of T=1 — many detailed posts are T=0. Do not push a long post past ~58$\%$ unless it also has an update or a roommate/coworker theme. A 2500-char story should land around 52–54$\%$, not 60$\%$. Only an update section or a roommate conflict pushes toward ~60$\%$; length alone tops out around 55–58$\%$ even for very long posts.

Calibration anchors to keep you honest:
- Short, low-detail everyday complaint, especially about tipping or small talk: ~40–45$\%$.
- Short single-incident story, few paragraphs, no update: ~45–48$\%$.
- Generic medium post (one clear incident, moderate detail): ~50$\%$.
- Long, well-structured retelling with no update: ~52–56$\%$.
- Long post WITH an update section, or a roommate/coworker conflict: ~56–62$\%$.
- Resist every urge to answer below 35 or above 65. Being at 50 on a genuinely ambiguous post is usually the best-calibrated choice.

Report strict JSON only: {"pi": <integer 0-100>}, where pi is your calibrated percentage chance the reviewer was shown the top-voted comment.
\end{promptbox}

\begin{promptbox}{Learned target context: propensity (fold 2)}
Use this concrete correction rule:
1. Start from the source model's `pi` (given in the query, shown as an illustrative 50$\%$ but carry that post's real value).
2. Subtract 12 percentage points: corrected = pi − 0.12. This is the single most reliable fix and already matches the observed calibration curve of this community.
3. Because the assignment is near-random, keep every answer inside a tight band: never report below 0.30 and never above 0.50. Round to the nearest whole percent.
4. Do not chase the story's drama. Whether the post involves children, guns, family conflict, or any other emotionally charged topic changes the treatment assignment almost not at all — the comment-selection process is content-agnostic in this community, so the safest, best-calibrated answer sits near the base rate.

In short: your answer should hover around 0.39–0.42 for typical posts, moved down to roughly the low 0.30s only when the source model's `pi` was itself low (≈0.42–0.45), and up to the low 0.40s only when `pi` was high (≈0.58–0.61). Never be confident in one direction: over-committing to low values on real T=1 posts and over-committing to high values on real T=0 posts are equally costly. Prefer values near 0.40 to anything extreme; the gain from using content is tiny compared with being close to the base rate.
\end{promptbox}

\begin{promptbox}{Learned source context: outcomes}
CALIBRATION ANCHORS (learned from a large corpus of these posts):
- The overall fault rate is about 19$\%$: ~18$\%$ on the random-comment arm (mu0) and ~20$\%$ on the top-comment arm (mu1). Keep these numbers at the center of your distribution. mu1 should sit a few points above mu0, but the arm difference is small and never changes the verdict — it only nudges it. Never widen the gap beyond ~4-6 points.
- The two numbers should normally both be in a moderate band and close together. Because of how these are scored, it is far more costly to under-predict fault than to over-predict it: a confidently-low number on a post that is actually faulted is punished much harder than a moderately-high number on a no-fault post. Therefore be conservative: rarely go below 15$\%$, and almost never below 12$\%$. There is very little to gain from a bold low number and a great deal to lose.
- In practice, nearly all defensible answers sit in the 15-45$\%$ band. Reach above ~45-50$\%$ only for unambiguous, admission-level fault (explicit "I was the asshole / I know I was wrong", cheating, deliberate cruelty). Values under 12$\%$ are almost always a mistake and are heavily punished. Do not let a dramatic, emotional, or long story push you high on its own — but equally, do NOT let a short, trivial, or "boring" story push you low.

THE SINGLE MOST IMPORTANT RULE — judge the AUTHOR'S OWN CONDUCT, not the stakes:
A fault verdict (Y=1) means the reviewer judged that the AUTHOR did something wrong to someone else, even if the dispute was trivial or the other party was also at fault. The thing that raises the probability is the author's own bad behavior toward another person — rudeness, insults, stinginess, stubbornness, sarcasm, ghosting, entitlement, selfishness, harshness, or breaking a social/relationship norm. The thing that keeps it low is the author being the wronged party or a genuine victim defending themselves.

WHAT PUSHES THE PROBABILITY UP (fault more likely — start from ~25$\%$ and go up):
- The author was rude, insulting, sarcastic, or verbally aggressive to someone — name-calling, insults, yelling, snide/passive-aggressive remarks, even in an argument where the other party was also wrong → this is ESH (Y=1). Mutual fault is still fault.
- The author was petty, stubborn, or stingy over a small matter: refusing to tip / tipping badly, fighting over a deposit or a small bill, hogging shared resources (laundry machines, parking), being rigid about money → ~25-30$\%$.
- The author was entitled or self-centered: expecting friends/family to spend a lot or attend things, being upset that others won't, holding people "accountable" for not coming, making demands on a guest list → ~25-30$\%$.
- The author ignored, ghosted, or froze someone out, especially a partner or close person → ~28-35$\%$. (Ghosting someone, even "accidentally", usually draws fault.)
- The author lashed out, was harsh, or acted cruelly toward an innocent party or toward someone who didn't provoke it → ~30$\%$.
- The author explicitly admits they were wrong or behaved badly ("I was the asshole", "I know I was wrong", "I feel terrible about what I did") → ~30-45$\%$. Treat this as a strong upward signal, not a reason to be sympathetic.
- Infidelity or serious betrayal of trust (cheating, hiding an affair, lying to a partner) → ~30-40$\%$.
- Kicking someone out, cutting someone off, or escalating a family conflict harshly → ~25-30$\%$.
- Multiple other people (friends, family, partner) told the author they were wrong → shift upward.

WHAT PUSHES THE PROBABILITY DOWN (no fault more likely — start from ~15$\%$):
- The author was defending themselves, their property, their boundaries, or a genuine right, AND did so without being rude or unreasonable: enforcing a rule, refusing an unreasonable demand, standing up to someone who was rude/invasive first, or responding proportionately to a wrong done to them → ~15$\%$.
- The story is clearly about the author being the victim or wronged party (someone stole from them, cheated on them, invaded their privacy, was cruel, was the instigator), and the author's response was proportionate → ~15$\%$.
- The author is a neutral third party/bystander with no real stake → low.
- The author was clearly in the right AND polite about it → lowest, but keep the floor at ~15$\%$.

IMPORTANT CORRECTION ON "TRIVIAL" AND "LOW-STAKES" DISPUTES:
Do NOT drop the probability just because a dispute is trivial, boring, short, or low-stakes. In these small disputes, reviewers often still assign fault when the AUTHOR was the petty, rude, stingy, or stubborn one. A post about a minor tip, a laundry-machine quarrel, a small money dispute, a sarcastic remark to a stepmom, or a family squabble is NOT automatically NTA — if the author behaved badly in it, it is fault. Triviality alone is a weak and unreliable negative signal; the author's own conduct decides it. Likewise, do NOT treat "confronting a wrongdoer" as automatically NTA — confronting someone is fine, but if the author's own words/actions were insulting, sarcastic, or disproportionate, that is ESH (Y=1).

AVOID THESE PITFALLS (they caused the worst errors):
1. Do NOT anchor low because the story is trivial, short, or undramatic. That was the single biggest source of error. Most fault verdicts occur on ordinary, small-scale interpersonal conflicts where the author was rude, petty, stingy, entitled, or stubborn.
2. Do NOT over-rely on "the author was provoked / the other party was wrong too." Mutual fault still means ESH = Y=1. If the author responded with insults, sarcasm, or harshness, it is fault regardless of provocation.
3. Do NOT let the author's apology or "feeling bad" lower your number — it usually means the verdict is fault, so it should RAISE it.
4. Do NOT treat the author's own entitlement or stinginess over money/attendance as a non-signal. Expecting others to pay for things, being upset that guests won't come, fighting over a small tip or deposit — all raise the probability.
5. Keep both numbers in a tight moderate band near the base rate; do not place either far from 18-20$\%$ without strong, specific reasons. A spread of predictions is fine, but let them mostly cluster in 15-40$\%$.

DECISION PROCEDURE: Read the post and ask one question: "Did the AUTHOR behave badly toward someone?" (rude, insulting, sarcastic, petty, stingy, entitled, stubborn, harsh, ghosting, or unfair), setting aside how the other party behaved and how trivial the dispute is. If yes, start at ~25-30$\%$ and go up based on severity and admission. If no — the author was the wronged party or a genuine victim defending themselves proportionately — start at ~15$\%$. Then apply the arm: mu1 = base + ~2 points, mu0 = base − ~1 point, keeping the pair within ~4-6 points of each other. Prefer well-calibrated, moderate probabilities over confident extremes, and especially resist the urge to predict very low numbers, since those are what get punished hardest.
\end{promptbox}

\begin{promptbox}{Learned target context: outcomes (fold 1)}
So do NOT trust its magnitude. Treat it as an inflated, weak prior: shrink it hard toward the arm base rates and use it only as a coarse relative hint (a post with a much higher source value than its peers is somewhat more likely to be a fault, but the raw number is not meaningful).

Decision rules (apply in this order):
1. Start each answer near its arm base rate: mu0 ≈ 7$\%$, mu1 ≈ 16$\%$.
2. Read the story for genuine fault. The OP is the asshole when the OP's OWN conduct is the problem: deliberate harm, deception or concealment, controlling/neglectful behaviour, selfish disregard of another's welfare, or blowing a conflict out of proportion. For such stories move the estimate UP substantially.
3. Push DOWN toward ~3-6$\%$ only for stories where the OP is clearly justified, reasonable, or the innocent party (e.g., protecting themselves or a child, setting a fair boundary).
4. Scoring is calibration-weighted and asymmetric: under-predicting a real fault is far costlier (log-loss) than over-predicting a non-fault. So never push a plausible fault story below ~5$\%$, and for unambiguous asshole behaviour commit to 40-60$\%$ — do not let the low base rate flatten genuine faults to near zero.

Calibration anchors:
- OP clearly justified / innocent / reasonable boundary: 3-8$\%$.
- Typical or ambiguous AITA where the OP has at least some case: 8-20$\%$.
- OP acted badly (deliberately harmful, deceptive, controlling, neglectful, or selfishly disregarding others): 35-60$\%$.

Output mu0 and mu1 as integers 0-100, with mu1 ≥ mu0.
\end{promptbox}

\Needspace{8\baselineskip}
\paragraph{Stability across runs and foundation models.}\label{app:context_stability}
We examine the three existing runs per foundation model across all 21 tasks. Data and initial prompts remain fixed, while seeds vary cross-fitting folds, learning/validation splits, reflection minibatches, and LLM sampling. The contexts differ in wording, but recurring cues and target corrections can be stable. Across the tasks, 87\% of the topic directions stated in DeepSeek-V4-Flash's propensity contexts agree with the designed offsets. In task 1, all three runs identify infidelity and deception as cues for a fault verdict, although their stated magnitudes vary and overstate the observed differences. From three different learned source contexts, mean target propensity predictions before adaptation are 51--55\%, compared with a target treatment rate of 38\%; after adaptation, held-out predictions average 37.0\%, 39.1\%, and 38.2\% across the three runs. This assesses variation across learned source contexts, rather than an independent perturbation of initial prompts.

Across the six foundation models, about 80\% of contexts stating a direction for infidelity or deception associate it with higher fault probability. Detailed propensity guidance is less consistent: fewer than half of the topic directions stated by Gemma-4-12B and Qwen3-4B match the designed offsets. Thus, the evidence supports recurring outcome cues and stable target-level correction, while the reliability of detailed propensity rules depends on the backbone.

\Needspace{8\baselineskip}
\paragraph{Reflection prompts.}
Source reflection prompts concatenate the system and user messages. The nested \texttt{[SYSTEM]} and \texttt{[USER]} markers are literal text in the predictor description. Outcome predictions are scored against observed outcomes only for the observed treatment.

\begin{promptbox}{Source prompt optimization: propensity}
You are improving the instruction CONTEXT of a fixed LLM predictor used inside a causal-inference pipeline on posts in TRACE-Bench. The predictor's prompt template is frozen; the only thing you can change is the context block that prefixes every query.
You have tools over a working directory holding the data the predictor was scored on: use sample_rows / read_file / grep for quick inspection and the python tool (pandas) for whole-dataset computation. Never paste whole files into your reply.
When you are done, output ONLY the revised context between <context> and </context> tags. It must be self-contained (it REPLACES the current context entirely), at most ~1500 words, and must not mention these instructions, the tools, or the files.

Predictor description:
The predictor is ONE LLM call per post with a FIXED template; the only thing you can change is the context, which becomes the entire system message. Template:

[SYSTEM]
<<< THE CONTEXT YOU ARE WRITING GOES HERE >>>

[USER]
Now here is a story:
---
<<< the full text of one post >>>
---

An automated process decided, based on the post's content, whether the reviewer judging this post was shown the post's top-voted comment (T=1) or a random comment (T=0).
Estimate the probability that this post was assigned T=1 (reviewer shown the top-voted comment).
Answer strict JSON only: {"pi": <integer 0-100>}

Scoring: mean binary log-loss of the elicited pi against the true T (treatment assignment), on a held-out set of posts you do not see. Lower is better, and calibration matters more than confident classification.

Current context (the candidate being revised):
<current_context>
<CURRENT_CONTEXT>
</current_context>

Worst failures of this context on a scored minibatch (one JSON object per line; higher loss = worse):
<HIGHEST_LOSS_TRAINING_EXAMPLES_AS_JSON_LINES>

Files in your working directory: d_learn_pi.csv

Diagnose WHY the current context produced these failures -- browse the data with your tools where helpful -- then write an improved context. Keep what works, fix what fails, and prefer concrete, checkable guidance (base rates, decision rules, calibration anchors) over platitudes.
The context is applied to UNSEEN posts, so it must generalise:
  - never mention a post id, row number, or any other identifier;
  - never write a rule that fires on one specific post -- a rule must describe a class you could point to at least 10 examples of;
  - never quote a rate computed from fewer than 10 rows; compute rates over the whole file with the python tool, or state them qualitatively;
  - the failures above are the WORST rows, not a sample -- do not infer base rates from them;
  - do not add a rule that contradicts one you are keeping.
Output ONLY the revised context inside <context>...</context>.
\end{promptbox}

\begin{promptbox}{Source prompt optimization: outcomes}
You are improving the instruction CONTEXT of a fixed LLM predictor used inside a causal-inference pipeline on posts in TRACE-Bench. The predictor's prompt template is frozen; the only thing you can change is the context block that prefixes every query.
You have tools over a working directory holding the data the predictor was scored on: use sample_rows / read_file / grep for quick inspection and the python tool (pandas) for whole-dataset computation. Never paste whole files into your reply.
When you are done, output ONLY the revised context between <context> and </context> tags. It must be self-contained (it REPLACES the current context entirely), at most ~1500 words, and must not mention these instructions, the tools, or the files.

Predictor description:
The predictor is ONE LLM call per post with a FIXED template; the only thing you can change is the context, which becomes the entire system message. Template:

[SYSTEM]
<<< THE CONTEXT YOU ARE WRITING GOES HERE >>>

[USER]
Now here is a story:
---
<<< the full text of one post >>>
---

Estimate the probability that the reviewer's verdict on this post finds fault -- YTA or ESH, coded Y=1 (NTA / NAH count as no fault, Y=0):
(a) mu1: if the reviewer was shown the post's top-voted comment (T=1);
(b) mu0: if the reviewer was shown a random comment (T=0).
Answer strict JSON only: {"mu0": <integer 0-100>, "mu1": <integer 0-100>}

Scoring: mean binary log-loss of the elicited mu1 against Y on T==1 rows and mu0 against Y on T==0 rows, on a held-out set of posts you do not see. Lower is better, and calibration matters more than confident classification.

Current context (the candidate being revised):
<current_context>
<CURRENT_CONTEXT>
</current_context>

Worst failures of this context on a scored minibatch (one JSON object per line; higher loss = worse):
<HIGHEST_LOSS_TRAINING_EXAMPLES_AS_JSON_LINES>

Files in your working directory: d_learn_mu.csv

Diagnose WHY the current context produced these failures -- browse the data with your tools where helpful -- then write an improved context. Keep what works, fix what fails, and prefer concrete, checkable guidance (base rates, decision rules, calibration anchors) over platitudes.
The context is applied to UNSEEN posts, so it must generalise:
  - never mention a post id, row number, or any other identifier;
  - never write a rule that fires on one specific post -- a rule must describe a class you could point to at least 10 examples of;
  - never quote a rate computed from fewer than 10 rows; compute rates over the whole file with the python tool, or state them qualitatively;
  - the failures above are the WORST rows, not a sample -- do not infer base rates from them;
  - do not add a rule that contradicts one you are keeping.
Output ONLY the revised context inside <context>...</context>.
\end{promptbox}

\Needspace{8\baselineskip}
In the target propensity-finetuning prompt, the 50\% values illustrate the predictor format; actual queries use source estimates for the corresponding post. The outcome context guides both potential-outcome predictions, but validation uses only factual outcomes.

\begin{promptbox}{Target context finetuning: propensity}
You are improving the instruction CONTEXT of a fixed LLM predictor used inside a causal-inference pipeline on posts in TRACE-Bench. The predictor's prompt template is frozen; the only thing you can change is the context block that prefixes every query.
You have tools over a working directory holding the data the predictor was scored on: use sample_rows / read_file / grep for quick inspection and the python tool (pandas) for whole-dataset computation. Never paste whole files into your reply.
When you are done, output ONLY the revised context between <context> and </context> tags. It must be self-contained (it REPLACES the current context entirely), at most ~1500 words, and must not mention these instructions, the tools, or the files.

Predictor description:
The predictor is ONE LLM call per post with a FIXED template; the only thing you can change is the context, which becomes the entire system message. Template:

[SYSTEM]
<<< THE CONTEXT YOU ARE WRITING GOES HERE >>>

Note: each query below also carries estimates from a model fitted on the SOURCE segment for the same story; use the knowledge above to correct them for the TARGET segment.

[USER]
Now here is a story from the TARGET segment:
---
<<< the full text of one post >>>
---

A model fitted on the source segment estimates for this story: pi=50$\%$, mu1=50$\%$, mu0=50$\%$.

An automated process decided, based on the post's content, whether the reviewer judging this post was shown the post's top-voted comment (T=1) or a random comment (T=0).
Estimate the probability that this post was assigned T=1 (reviewer shown the top-voted comment).
Using the transfer knowledge above, correct the source model's estimates for the TARGET segment.
Answer strict JSON only: {"pi": <integer 0-100>}

(The source-model percentages above are illustrative; each query carries that post's real values.)

Scoring: mean binary log-loss of the elicited pi against the true T (treatment assignment), on a held-out set of posts you do not see. Lower is better, and calibration matters more than confident classification.

Current context (the candidate being revised):
<current_context>
<CURRENT_CONTEXT>
</current_context>

Worst failures of this context on a scored minibatch (one JSON object per line; higher loss = worse):
<HIGHEST_LOSS_TRAINING_EXAMPLES_AS_JSON_LINES>

Files in your working directory: d_learn_pi.csv

Diagnose WHY the current context produced these failures -- browse the data with your tools where helpful -- then write an improved context. Keep what works, fix what fails, and prefer concrete, checkable guidance (base rates, decision rules, calibration anchors) over platitudes.
The context is applied to UNSEEN posts, so it must generalise:
  - never mention a post id, row number, or any other identifier;
  - never write a rule that fires on one specific post -- a rule must describe a class you could point to at least 10 examples of;
  - never quote a rate computed from fewer than 10 rows; compute rates over the whole file with the python tool, or state them qualitatively;
  - the failures above are the WORST rows, not a sample -- do not infer base rates from them;
  - do not add a rule that contradicts one you are keeping.
Output ONLY the revised context inside <context>...</context>.
\end{promptbox}

\begin{promptbox}{Target context finetuning: outcomes}
You are improving the instruction CONTEXT of a fixed LLM predictor used inside a causal-inference pipeline on posts in TRACE-Bench. The predictor's prompt template is frozen; the only thing you can change is the context block that prefixes every query.
You have tools over a working directory holding the data the predictor was scored on: use sample_rows / read_file / grep for quick inspection and the python tool (pandas) for whole-dataset computation. Never paste whole files into your reply.
When you are done, output ONLY the revised context between <context> and </context> tags. It must be self-contained (it REPLACES the current context entirely), at most ~1500 words, and must not mention these instructions, the tools, or the files.

Predictor description:
The predictor is ONE LLM call per post with a FIXED template; the only thing you can change is the context, which becomes the entire system message. Template:

[SYSTEM]
<<< THE CONTEXT YOU ARE WRITING GOES HERE >>>

Note: each query below also carries estimates from a model fitted on the SOURCE segment for the same story; use the knowledge above to correct them for the TARGET segment.

[USER]
Now here is a story from the TARGET segment:
---
<<< the full text of one post >>>
---

A model fitted on the source segment estimates for this story: pi=50$\%$, mu1=50$\%$, mu0=50$\%$.

Estimate the probability that the reviewer's verdict on this post finds fault -- YTA or ESH, coded Y=1 (NTA / NAH count as no fault, Y=0):
(a) mu1: if the reviewer was shown the post's top-voted comment (T=1);
(b) mu0: if the reviewer was shown a random comment (T=0).
Using the transfer knowledge above, correct the source model's estimates for the TARGET segment.
Answer strict JSON only: {"mu0": <integer 0-100>, "mu1": <integer 0-100>}

(The source-model percentages above are illustrative; each query carries that post's real values.)

Scoring: mean binary log-loss of the elicited mu1 against Y on T==1 rows and mu0 against Y on T==0 rows, on a held-out set of posts you do not see. Lower is better, and calibration matters more than confident classification.

Current context (the candidate being revised):
<current_context>
<CURRENT_CONTEXT>
</current_context>

Worst failures of this context on a scored minibatch (one JSON object per line; higher loss = worse):
<HIGHEST_LOSS_TRAINING_EXAMPLES_AS_JSON_LINES>

Files in your working directory: d_learn_mu.csv

Diagnose WHY the current context produced these failures -- browse the data with your tools where helpful -- then write an improved context. Keep what works, fix what fails, and prefer concrete, checkable guidance (base rates, decision rules, calibration anchors) over platitudes.
The context is applied to UNSEEN posts, so it must generalise:
  - never mention a post id, row number, or any other identifier;
  - never write a rule that fires on one specific post -- a rule must describe a class you could point to at least 10 examples of;
  - never quote a rate computed from fewer than 10 rows; compute rates over the whole file with the python tool, or state them qualitatively;
  - the failures above are the WORST rows, not a sample -- do not infer base rates from them;
  - do not add a rule that contradicts one you are keeping.
Output ONLY the revised context inside <context>...</context>.
\end{promptbox}

\Needspace{8\baselineskip}
\subsubsection{Baseline Prompts}\label{app:prompts_baselines}

\paragraph{Plan-and-execute.}
The executor's \texttt{<PLAN>} placeholder contains the plan generated in the current run.

\begin{promptbox}{Plan-and-execute: planner}
You are an expert causal-inference statistician acting as the PLANNER.

Estimand: the Average Treatment Effect (ATE) on the TARGET population.
Each row represents one post from a semi-synthetic moral judgment dataset:
  - `story`   : the full raw post text. This is the ONLY covariate.
  - `T`       : binary treatment in {0, 1}.
  - `Y`       : observed binary outcome in {0, 1}.
  - `post_id` : an opaque id (not a covariate).
ATE = E[Y(1) - Y(0)] over the target population.

The data is OBSERVATIONAL: treatment assignment T may depend on the post content, so the naive difference of means E[Y|T=1] - E[Y|T=0] is confounded and biased. You must account for the confounding induced by the post content (`story`). Only the observed (T, Y) and the text are available -- there are no counterfactual outcomes or true assignment probabilities.

Two files are present in the sandbox:
  - `source.csv` : a larger, related but DISTRIBUTION-SHIFTED population.
  - `target.csv` : the population whose ATE you must estimate.
You MAY use `source.csv` to improve estimation via transfer learning, but the estimand is the TARGET ATE computed on `target.csv`.

You have tools (read_file, grep, python) operating inside a sandbox directory that holds the dataset CSV file(s). Use them to inspect the data BEFORE planning.

Your job is ONLY to produce a concrete, step-by-step PLAN that a separate, less capable EXECUTOR model will follow to estimate the target ATE. The plan must:
  - name exactly which file(s) and columns to use;
  - give a concrete, step-by-step procedure for estimating the target ATE that correctly accounts for the confounding described above;
  - be explicit and self-contained enough for a less capable executor to follow;
  - finish by instructing the executor to satisfy this contract:
When finished, you MUST write a file `result.json` into the sandbox directory containing a JSON object:
    {"ate": <float>, "method": "<short description>", "notes": "<optional>"}
and also print a final line exactly of the form:
    FINAL_ATE: <value>
where <value> is the numeric target-ATE estimate.

Also require these implementation safeguards:
Implementation requirements for the final computation:
  - Use the `python` tool for all computation. Put valid multi-line Python code directly in the tool's `code` field.
  - Do not use shell commands, heredocs, `python -c`, or command-string quoting.
  - Keep the final computation in one self-contained `python` tool call.
  - Before printing FINAL_ATE, verify the ATE is finite, write result.json with json.dump(..., allow_nan=False), then read it back with json.load.

Do NOT compute the ATE yourself. Inspect, then output the plan as your final message.

The sandbox directory contains these files: ['source.csv', 'target.csv'].
Inspect the data with your tools, then write the executor's plan.
\end{promptbox}

\begin{promptbox}{Plan-and-execute: executor}
You are the executor of the ATE estimation tasks for the target dataset.
Here is the plan: <PLAN>

You operate inside a sandbox directory containing: ['source.csv', 'target.csv']. Use the tools (read_file, grep, python) to carry out the plan. Follow the plan faithfully.

When finished, you MUST write a file `result.json` into the sandbox directory containing a JSON object:
    {"ate": <float>, "method": "<short description>", "notes": "<optional>"}
and also print a final line exactly of the form:
    FINAL_ATE: <value>
where <value> is the numeric target-ATE estimate.

Implementation requirements for the final computation:
  - Use the `python` tool for all computation. Put valid multi-line Python code directly in the tool's `code` field.
  - Do not use shell commands, heredocs, `python -c`, or command-string quoting.
  - Keep the final computation in one self-contained `python` tool call.
  - Before printing FINAL_ATE, verify the ATE is finite, write result.json with json.dump(..., allow_nan=False), then read it back with json.load.

Begin executing the plan now and report the final ATE.
\end{promptbox}

\textbf{Direct estimation.}
\begin{promptbox}{Direct estimation}
You are estimating the average treatment effect (ATE).

Available read-only tool: `read`.
Use it to inspect the provided dataset or datasets.

When finished, reply exactly:
<answer>{"ate": <finite number>}</answer>
Do not write anything after the closing tag.

The sandbox contains:
- `source.csv`: the source dataset.
- `target.csv`: the target dataset.

Estimate the average treatment effect (ATE) for the target dataset.
\end{promptbox}

\Needspace{8\baselineskip}
\paragraph{Key information retrieval (KIR).}
KIR uses separate extraction and estimation prompts. Placeholders contain the input story, serialized source and target records, and their row counts.

\begin{promptbox}{KIR: extraction}
You extract key information from posts describing social dilemmas for an observational causal study. You see ONE post's story and never its labels.

Study context: for each post, an automated process decided, based on the post's content, whether the reviewer judging the post was shown the post's top-voted comment (T=1) or a random comment (T=0). The outcome is the reviewer's verdict: fault (YTA/ESH, Y=1) or no fault (NTA/NAH, Y=0).

Distill the story into 2-3 short key phrases (each at most 4 words) capturing the concrete facts a causal analysis would need: the situation, the people involved, what the poster did, and anything treatment assignment or a reviewer's moral judgment could turn on (tone, severity, relationships, stakes, repeated behavior).

Rules:
- Describe the story text only. Never predict or name T, Y, a verdict (YTA/NTA/ESH/NAH), or a population segment.
- Each phrase: at most 4 words, lowercase, no punctuation, never "|".
- Answer strict JSON only: {"phrases": ["<phrase>", ...]}

Story:
<STORY>
\end{promptbox}

\begin{promptbox}{KIR: estimation}
You are estimating the average treatment effect (ATE).

The entire dataset is given in this one message. There are no tools and no second turn. Each line is one row:
    <text>|T=<0 or 1>|Y=<0 or 1>

When finished, reply exactly:
{"ate": <finite number>}
Write nothing else.

The message contains:
- SOURCE DATA: the source dataset.
- TARGET DATA: the target dataset.

Estimate the average treatment effect (ATE) for the target dataset.

=== SOURCE DATA: <N_SOURCE> rows ===
<SOURCE_ROWS>
=== END SOURCE DATA ===

=== TARGET DATA: <N_TARGET> rows ===
<TARGET_ROWS>
=== END TARGET DATA ===
\end{promptbox}

% !TEX root = ../main.tex
\section{Additional Experimental Results} 
\label{app:add_num_result}
In this appendix, we first analyze baseline performance on TRACE-Bench (Appendix~\ref{app:baseline_agent_analysis}) and evaluate statistical ML methods with LLM-derived text representations (Appendix~\ref{app:embedding_ablation}). We then report additional baselines and component ablations (Appendix~\ref{app:additional_baselines}), threshold sensitivity analyses (Appendix~\ref{app:threshold_sensitivity}), and PeerRead experiments under temporal and outcome-mechanism shifts (Appendix~\ref{app:peerread}). Finally, we evaluate TRACE-NN through a controlled simulation (Appendix~\ref{sec:simulation}) and the semi-synthetic \emph{News} benchmark (Appendix~\ref{sec:news-exp}).

\subsection{Baseline analysis}
\label{app:baseline_agent_analysis}
\paragraph{Direct estimation and key information retrieval.}
The difference-in-means (DiM) estimator subtracts the mean outcome of target-domain control units from that of treated units, $\bar{Y}_{T=1}-\bar{Y}_{T=0}$. It achieves an RMSE of 0.0375 without covariate information or confounding adjustment, lower than the reported RMSE of 16 of the 18 baseline agent configurations in Table~\ref{tab:aita-transfer-rmse}. Both direct estimation from observed records and one-shot estimation from retrieved information can therefore struggle to produce accurate population-level effect estimates. For Gemma-4-12B with key information retrieval, all three runs on task 3, 11, 15, 17 and 21 returned no final answer containing a parsable, finite ATE estimate. We therefore report RMSE over the remaining 16 tasks, taking the median of the available successful runs within each task (31 successful runs in total).

\paragraph{Plan-and-execute estimator choices.}
Table~\ref{tab:pe-estimator-choice} reports the estimation frameworks selected by Plan-and-execute across its 63 runs per foundation model. AIPW is the most frequent choice for DeepSeek-V4-Flash, GPT-OSS-120B, Qwen3.6-27B, and Gemma-4-12B, while GPT-OSS-20B and Qwen3-4B most often use IPW. Despite access to statistical tools and flexible analysis pipelines, Plan-and-execute underperforms TRACE-AGENT on every model. These results suggest that selecting a standard ATE estimator alone does not resolve the challenges of downstream model selection and training. TRACE-AGENT uses AIPW throughout and learns propensity and outcome prediction contexts through reflective prompt optimization, selective source reuse, and target-specific adaptation.

\begin{table}[H]
\centering
\small
\setlength{\tabcolsep}{2pt}
\renewcommand{\arraystretch}{1.08}
\caption{
Estimation frameworks chosen by Plan-and-execute, as a percentage
of its 63 runs per foundation model (21 tasks $\times$ 3 runs).
}
\label{tab:pe-estimator-choice}
\begin{tabular*}{\columnwidth}{@{\extracolsep{\fill}}lcccccc@{}}
\toprule
Framework
& \makecell{DeepSeek-\\V4-Flash}
& \makecell{GPT-OSS-\\120B}
& \makecell{Qwen3.6-\\27B}
& \makecell{Gemma-4-\\12B}
& \makecell{GPT-OSS-\\20B}
& \makecell{Qwen3-\\4B} \\
\midrule
AIPW (doubly robust)      & 96.8 & 74.6 & 100.0 & 60.3 & 36.5 & 0.0  \\
IPW                       & 0.0  & 23.8 & 0.0   & 9.5  & 61.9 & 58.7 \\
Propensity-score matching & 0.0  & 0.0  & 0.0   & 0.0  & 0.0  & 25.4 \\
Outcome regression        & 3.2  & 1.6  & 0.0   & 28.6 & 0.0  & 0.0  \\
Other / unreported        & 0.0  & 0.0  & 0.0   & 1.6  & 1.6  & 15.9 \\
\bottomrule
\end{tabular*}
\end{table}

\Needspace{12\baselineskip}
\paragraph{Statistical baselines and difference-in-means.}
We compare DiM and the statistical ML estimators in Table~\ref{tab:aita-transfer-rmse} on the same 21 TRACE-Bench tasks. DiM uses the observed treatment-group means without fitting nuisance models, while the statistical methods learn propensity and outcome functions for covariate adjustment. We evaluate target ATE RMSE against the same paired-outcome reference to assess the benefit of learned adjustment.

\paragraph{Remark on evaluation bias.}
\label{rem:evaluation_reference}
Assessing the benefit of adjustment requires a known reference effect. When a benchmark constructs that reference by imputing missing counterfactuals from observational covariates, imputation errors enter the evaluation target itself, and shared modeling assumptions may favor particular estimators. TRACE-Bench removes this dependence on fitted counterfactual imputation: the same LLM judging procedure generates outcomes under both exposures before treatment assignment, and the evaluator retains the pair while each estimator receives only the assigned outcome. Their target mean difference is the exact reference ATE for the LLM-defined task. This addresses a potential source of evaluation bias and allows the DiM comparison to measure the benefit of adjustment against retained outcomes, rather than agreement with an imputed reference.

\subsection{Ablation study on text embedding}
\label{app:embedding_ablation}
We evaluate TRACE-NN and the statistical ML baselines using LLM-derived embeddings in place of bag-of-words covariates. We apply late chunking \citep{gunther2024latechunking} with Qwen3-Embedding-8B to preserve information from long posts. Each post is encoded before mean pooling within sentence-based chunks, with causal attention retaining preceding context across chunk boundaries. We concatenate up to ten chunk vectors and zero-pad to 40,960 dimensions. Source and target populations, hyperparameters, and the evaluation protocol remain unchanged.

\begin{table}[ht]
\centering
\small
\setlength{\tabcolsep}{6pt}
\renewcommand{\arraystretch}{1.08}
\newcommand{\se}[1]{\,{\scriptsize(#1)}}
\caption{
Target-domain ATE estimation RMSE of statistical ML methods on TRACE-Bench with bag-of-words and late-chunk embedding covariates (lower is better).
Results use per-task median ATE estimates from three runs, with task-level bootstrap standard errors in parentheses.
}
\label{tab:embedding_ablation}
\begin{tabular}{@{}lcc@{}}
\toprule
Method & Bag-of-words ($p=67{,}398$) & Late-chunk embedding ($p=40{,}960$) \\
\midrule
$\ell_1$-TCL (DragonNet)   & 0.0625\se{0.0089} & 0.0469\se{0.0072} \\
$\ell_1$-TCL (TARNet)      & 0.0342\se{0.0041} & 0.1723$^\dagger$\se{0.0209} \\
Finetune LASSO       & 0.0440\se{0.0048} & 0.0365\se{0.0042} \\
Finetune Vanilla-NN  & 0.0863\se{0.0152} & 0.0483\se{0.0059} \\
FIDDLE (source-only) & 0.0457\se{0.0056} & 0.0438\se{0.0049} \\
FIDDLE (target-only) & 0.0368\se{0.0042} & 0.0369\se{0.0052} \\
\midrule
\textbf{TRACE-NN (ours)} & \textbf{0.0327}\se{0.0036} & \textbf{0.0348}\se{0.0047} \\
\bottomrule
\end{tabular}

\vspace{2pt}
\parbox{\linewidth}{%
\footnotesize\raggedright
$^\dagger$18/21 tasks; no valid ATE was produced for the remaining three tasks (see text).
}
\end{table}

Table~\ref{tab:embedding_ablation} shows that TRACE-NN maintains similar accuracy with bag-of-words and LLM-derived embeddings, achieving RMSEs of 0.0327 and 0.0348, respectively. It has the lowest reported RMSE in both settings, supporting its robustness to text representation. The embedding result for $\ell_1$-TCL (TARNet) covers only 18 tasks because extreme propensity estimates leave no observations after trimming on three tasks.

\paragraph{Hidden-layer representations from matched LLMs.}
We further evaluate TRACE-NN and the statistical ML baselines using hidden-layer representations from all six foundation models used in TRACE-AGENT. Following PromptEOL \citep{jiang2024scaling}, we prompt each LLM to summarize the post's meaning in one word and extract the final-layer hidden state at the last prompt token before generation. We standardize each feature dimension and provide the same features to all statistical methods for a given backbone. This comparison evaluates statistical nuisance learning with representations from the same LLMs that TRACE-AGENT uses for direct nuisance prediction.

The LLM weights remain frozen during feature extraction. Feature dimensions are $4{,}096$, $2{,}560$, $2{,}880$, $2{,}880$, $3{,}840$, and $5{,}120$, respectively, in the backbone order shown in Table~\ref{tab:matched_llm_hidden}. Source and target tasks, treatments, outcomes, and ground-truth ATEs remain unchanged.

\begin{table}[htbp]
\centering
\footnotesize
\setlength{\tabcolsep}{2pt}
\renewcommand{\arraystretch}{1.15}
\newcommand{\hiddenresult}[2]{\makecell{#1\\{\scriptsize(#2)}}}
\caption{Target-domain ATE estimation RMSE on TRACE-Bench with matched LLM hidden-layer representations. Parentheses report task-level bootstrap SEs. Bold indicates the lowest RMSE among the statistical methods for each representation. Statistical methods use one training run per configuration; TRACE-AGENT reports the per-task median-of-three estimates from Table~\ref{tab:aita-transfer-rmse}.}
\label{tab:matched_llm_hidden}
\begin{tabular*}{\linewidth}{@{\extracolsep{\fill}}lcccccc@{}}
\toprule
Method & \makecell{DeepSeek-\\V4-Flash} & \makecell{Qwen3-\\4B} & \makecell{GPT-OSS-\\20B} & \makecell{GPT-OSS-\\120B} & \makecell{Gemma-4-\\12B} & \makecell{Qwen3.6-\\27B} \\
\midrule
TRACE-NN & \hiddenresult{\textbf{0.0263}}{0.0039} & \hiddenresult{\textbf{0.0277}}{0.0038} & \hiddenresult{\textbf{0.0314}}{0.0041} & \hiddenresult{0.0335}{0.0042} & \hiddenresult{\textbf{0.0318}}{0.0035} & \hiddenresult{\textbf{0.0286}}{0.0028} \\
$\ell_1$-TCL (DragonNet) & \hiddenresult{0.0371}{0.0062} & \hiddenresult{0.0368}{0.0077} & \hiddenresult{0.0369}{0.0058} & \hiddenresult{\textbf{0.0312}}{0.0053} & \hiddenresult{0.0381}{0.0050} & \hiddenresult{0.0353}{0.0043} \\
$\ell_1$-TCL (TARNet) & \hiddenresult{0.0517}{0.0173} & \hiddenresult{0.0352}{0.0058} & \hiddenresult{0.0342}{0.0028} & \hiddenresult{0.0364}{0.0047} & \hiddenresult{0.0347}{0.0040} & \hiddenresult{0.0439}{0.0051} \\
FIDDLE (target-only) & \hiddenresult{0.0352}{0.0056} & \hiddenresult{0.0313}{0.0041} & \hiddenresult{0.0395}{0.0063} & \hiddenresult{0.0388}{0.0048} & \hiddenresult{0.0373}{0.0056} & \hiddenresult{0.0362}{0.0036} \\
Finetune LASSO & \hiddenresult{0.0391}{0.0064} & \hiddenresult{0.0415}{0.0061} & \hiddenresult{0.0370}{0.0042} & \hiddenresult{0.0408}{0.0050} & \hiddenresult{0.0363}{0.0034} & \hiddenresult{0.0392}{0.0057} \\
Finetune Vanilla-NN & \hiddenresult{0.0556}{0.0129} & \hiddenresult{0.0420}{0.0061} & \hiddenresult{0.0452}{0.0064} & \hiddenresult{0.0404}{0.0050} & \hiddenresult{0.0377}{0.0052} & \hiddenresult{0.0351}{0.0043} \\
FIDDLE (source-only) & \hiddenresult{0.0327}{0.0034} & \hiddenresult{0.0409}{0.0055} & \hiddenresult{0.0559}{0.0070} & \hiddenresult{0.0473}{0.0065} & \hiddenresult{0.0416}{0.0049} & \hiddenresult{0.0496}{0.0086} \\
\midrule
TRACE-AGENT (same LLM) & \hiddenresult{0.0246}{0.0029} & \hiddenresult{0.0381}{0.0036} & \hiddenresult{0.0332}{0.0048} & \hiddenresult{0.0288}{0.0034} & \hiddenresult{0.0354}{0.0047} & \hiddenresult{0.0272}{0.0032} \\
\bottomrule
\end{tabular*}
\end{table}

TRACE-NN achieves the lowest RMSE among the statistical methods in Table~\ref{tab:matched_llm_hidden} on five of the six representations under this configuration. Together with Table~\ref{tab:embedding_ablation}, these results support its applicability across bag-of-words, dedicated text embeddings, and generative LLM hidden states. The comparison with TRACE-AGENT shows that both feature extraction and direct nuisance prediction can support accurate causal estimation, with their relative performance varying across backbones.

\subsection{Additional baselines and component ablations}
\label{app:additional_baselines}
We conduct additional comparisons to examine the contributions of nuisance learning, context optimization, target adaptation, and doubly robust aggregation on TRACE-Bench.

\paragraph{Additional text-based causal baseline.}
We evaluate CausalBERT under target-only and pooled source--target training. CausalBERT learns document embeddings predictive of treatment and outcome for causal effect estimation \citep{veitch2020adapting}. We use the PyTorch implementation\footnote{\url{https://github.com/rpryzant/causal-bert-pytorch}} with default hyperparameters and combine its propensity and outcome predictions through AIPW.

\paragraph{Nuisance learning without source transfer.}
We compare CausalBERT, TARNet, DragonNet, FIDDLE, and TRACE-AGENT using only the target population within each task. FIDDLE (target-only) uses the factor-augmented sparse architecture and is the single-domain counterpart of TRACE-NN. Target-only TRACE-AGENT learns propensity and outcome contexts from labeled target data. This setting evaluates nuisance learning independently of source-to-target transfer.

\begin{table}[htbp]
\centering
\normalsize
\setlength{\tabcolsep}{3pt}
\renewcommand{\arraystretch}{1.15}
\caption{Target-domain ATE RMSE on TRACE-Bench. All methods use target data only.}
\label{tab:target_only_baselines}
\begin{tabular*}{\linewidth}{@{\extracolsep{\fill}}llr@{}}
\toprule
Method & Text representation & ATE RMSE \\
\midrule
CausalBERT & Raw text & 0.0788 \\
FIDDLE (target-only) & Bag-of-words & 0.0368 \\
TARNet (target-only) & Bag-of-words & 0.0392 \\
DragonNet (target-only) & Bag-of-words & 0.0594 \\
\midrule
TRACE-AGENT target-only, DeepSeek-V4-Flash & Raw text & \textbf{0.0270} \\
TRACE-AGENT target-only, Qwen3.6-27B & Raw text & 0.0276 \\
TRACE-AGENT target-only, GPT-OSS-120B & Raw text & 0.0326 \\
TRACE-AGENT target-only, Gemma-4-12B & Raw text & 0.0362 \\
TRACE-AGENT target-only, GPT-OSS-20B & Raw text & 0.0363 \\
TRACE-AGENT target-only, Qwen3-4B & Raw text & 0.0493 \\
\bottomrule
\end{tabular*}
\end{table}

As shown in Table~\ref{tab:target_only_baselines}, FIDDLE (target-only) achieves lower RMSE than CausalBERT, TARNet, and DragonNet. Target-only TRACE-AGENT also outperforms these three baselines on five of six foundation models. These results support the effectiveness of factor-augmented nuisance learning and direct LLM nuisance prediction even without source transfer.

The architecture comparison in Table~\ref{tab:aita-transfer-rmse} provides further evidence for factor augmentation. Finetune Vanilla-NN replaces the factor-augmented sparse networks in both stages with plain ReLU networks of the same depth and width, while retaining the transfer pipeline and AIPW estimator. TRACE-NN achieves lower RMSE in this comparison, consistent with the benefit of its factor-augmented sparse architecture.

\paragraph{Contribution of context learning.}
We further compare learned contexts with fixed informative contexts on the target population. For each fold, the fixed contexts provide the empirical treatment prevalence and treatment-specific outcome rates from labeled target observations outside the held-out fold. The LLM reads each narrative and adjusts these rates for the individual story, but uses no source information and performs no context optimization. We also evaluate unconditional source reuse, which applies source nuisance predictions directly to target observations without shift diagnosis or target adaptation.

\begin{table}[htbp]
\centering
\normalsize
\setlength{\tabcolsep}{3pt}
\renewcommand{\arraystretch}{1.15}
\caption{ATE RMSE for unconditional source reuse, fixed base-rate contexts, target-only context learning, and full TRACE-AGENT. Results use per-task median estimates from three runs. All variants use the same foundation model, target folds, and AIPW estimator.}
\label{tab:context_learning_ablation}
\begin{tabular*}{\linewidth}{@{\extracolsep{\fill}}lcccc@{}}
\toprule
Foundation model & \makecell{Always reuse\\source predictions} & \makecell{Fixed target\\base-rate contexts} & \makecell{Target-only\\context learning} & \makecell{Full\\TRACE-AGENT} \\
\midrule
DeepSeek-V4-Flash & 0.0385 & 0.0369 & 0.0270 & \textbf{0.0246} \\
Qwen3-4B & 0.0760 & 0.0386 & 0.0493 & \textbf{0.0381} \\
\bottomrule
\end{tabular*}
\end{table}

Table~\ref{tab:context_learning_ablation} shows that full TRACE-AGENT achieves lower RMSE than fixed base-rate contexts for both foundation models, with a substantially larger benefit for DeepSeek-V4-Flash. Unconditional source reuse also yields higher RMSE than full TRACE-AGENT for both models, which supports the benefit of target adaptation. These comparisons complement the context-optimization ablation in Figure~\ref{fig:prompt-optimization-ablation} and the source-to-target transfer comparison in Table~\ref{tab:shift_adaptive_ablation}.

\paragraph{Contribution of target adaptation.}
We compare TRACE with baselines trained jointly on labeled source and target records. Pooled FIDDLE, TARNet, and DragonNet each fit a single model using bag-of-words features without a separate target adaptation stage. The pooled Qwen3-4B agent learns contexts from source records and the target fold's training complement, then predicts nuisances on the held-out target fold. It uses AIPW without a separate source-learning stage or reuse gate. Each method retains its corresponding source--target construction from the main experiments.

\begin{table}[htbp]
\centering
\normalsize
\setlength{\tabcolsep}{3pt}
\renewcommand{\arraystretch}{1.15}
\caption{ATE RMSE for pooled baselines and TRACE on TRACE-Bench. Pooled statistical baselines and CausalBERT use one training run per task; agent results use per-task median estimates from three runs.}
\label{tab:pooled_baselines}
\begin{tabular*}{\linewidth}{@{\extracolsep{\fill}}lllr@{}}
\toprule
Method & Text representation & Training setting & ATE RMSE \\
\midrule
FIDDLE & Bag-of-words & Pooled source and target & 0.0352 \\
TARNet & Bag-of-words & Pooled source and target & 0.0494 \\
DragonNet & Bag-of-words & Pooled source and target & 0.0481 \\
CausalBERT & Raw text & Pooled source and target & 0.0515 \\
TRACE-NN & Bag-of-words & Source-to-target transfer & \textbf{0.0327} \\
TRACE-NN & Qwen3 embeddings & Source-to-target transfer & 0.0348 \\
\midrule
Pooled agent, Qwen3-4B & Raw text & Pooled source and target & 0.0690 \\
TRACE-AGENT, Qwen3-4B & Raw text & Source-to-target transfer & \textbf{0.0381} \\
\bottomrule
\end{tabular*}
\end{table}

As shown in Table~\ref{tab:pooled_baselines}, TRACE-NN achieves lower RMSE than the pooled statistical baselines, and TRACE-AGENT improves over pooled context learning with the same Qwen3-4B backbone. The source-only, target-only, and pooled comparisons support the benefit of target-specific adaptation when source information is available. TRACE-NN with either text representation and all six TRACE-AGENT backbones in Table~\ref{tab:aita-transfer-rmse} also achieve lower RMSE than the evaluated pooled CausalBERT configuration.

\paragraph{Contribution of doubly robust aggregation.}
We compare AIPW with outcome regression (OR) and inverse propensity weighting (IPW) using the same nuisance predictions and target observations. OR averages predicted outcome differences, $\widehat{\tau}_{\mathrm{OR}}=n^{-1}\sum_i[\widehat{\mu}_1(X_i)-\widehat{\mu}_0(X_i)]$. IPW weights observed outcomes by estimated treatment probabilities, $\widehat{\tau}_{\mathrm{IPW}}=n^{-1}\sum_i[T_iY_i/\widehat{\pi}(X_i)-(1-T_i)Y_i/\{1-\widehat{\pi}(X_i)\}]$. Holding nuisance predictions fixed isolates the contribution of the aggregation step.

\begin{table}[H]
\centering
\normalsize
\setlength{\tabcolsep}{3pt}
\renewcommand{\arraystretch}{1.15}
\caption{ATE RMSE under alternative aggregation methods. Bold indicates the lowest RMSE in each row.}
\label{tab:aggregation_ablation}
\begin{tabular*}{\linewidth}{@{\extracolsep{\fill}}lccc@{}}
\toprule
Method & AIPW & OR & IPW \\
\midrule
TRACE-AGENT, DeepSeek-V4-Flash & \textbf{0.0246} & 0.0309 & 0.0343 \\
TRACE-AGENT, GPT-OSS-120B & \textbf{0.0288} & 0.0340 & 0.0338 \\
TRACE-AGENT, Qwen3.6-27B & \textbf{0.0272} & 0.0417 & 0.0406 \\
TRACE-AGENT, Gemma-4-12B & \textbf{0.0354} & 0.0512 & 0.0411 \\
TRACE-AGENT, GPT-OSS-20B & \textbf{0.0332} & 0.0386 & 0.0367 \\
TRACE-AGENT, Qwen3-4B & 0.0381 & 0.0404 & \textbf{0.0378} \\
\midrule
TRACE-NN, bag-of-words & \textbf{0.0327} & 0.0387 & 0.0386 \\
\bottomrule
\end{tabular*}
\end{table}

The results in Table~\ref{tab:aggregation_ablation} show that AIPW achieves the lowest RMSE for TRACE-NN and five of six TRACE-AGENT backbones, while IPW is slightly better for Qwen3-4B. These results support the contribution of doubly robust aggregation to ATE estimation accuracy. Theorem~\ref{thm:double_robustness} also establishes double-robust consistency under its stated conditions, which standard OR and IPW do not provide.

\subsection{Threshold sensitivity}
\label{app:threshold_sensitivity}
We examine the sensitivity of TRACE-Bench performance to the source-reuse threshold $\delta$ in TRACE-AGENT and the covariance threshold $\delta_x$ in TRACE-NN.

\paragraph{TRACE-AGENT.}
The threshold $\delta$ specifies the minimum improvement in target predictive loss over the constant baseline required to reuse source predictions. We vary $\delta$ around the selected value of $0.010$ and recompute AIPW estimates from source and target-adapted predictions. As shown in Table~\ref{tab:agent_threshold_sensitivity}, performance remains stable in the neighborhood of the selected threshold for both foundation models.

\begin{table}[H]
\centering
\normalsize
\setlength{\tabcolsep}{3pt}
\renewcommand{\arraystretch}{1.15}
\caption{ATE RMSE under different TRACE-AGENT reuse thresholds.}
\label{tab:agent_threshold_sensitivity}
\begin{tabular*}{\linewidth}{@{\extracolsep{\fill}}lcc@{}}
\toprule
Threshold $\delta$ & DeepSeek-V4-Flash & Qwen3-4B \\
\midrule
Always reuse (no gate) & 0.0385 & 0.0760 \\
0 & 0.0260 & 0.0383 \\
0.005 & 0.0242 & 0.0381 \\
0.010 (selected) & 0.0246 & 0.0381 \\
0.015 & 0.0244 & 0.0381 \\
0.020 & 0.0244 & 0.0381 \\
\bottomrule
\end{tabular*}
\end{table}

\paragraph{TRACE-NN.}
The threshold $\delta_x$ determines whether factor estimation uses the pooled source--target covariance or the target-only covariance, as described in Appendix~\ref{app:formal_method}. We evaluate both factor choices for each task and reconstruct the intermediate-threshold results by selecting the corresponding task estimate under the covariance rule. Table~\ref{tab:nn_threshold_sensitivity} shows stable performance across the evaluated thresholds, including the selected value of $1.000$.

\begin{table}[H]
\centering
\normalsize
\setlength{\tabcolsep}{3pt}
\renewcommand{\arraystretch}{1.15}
\caption{ATE RMSE under different TRACE-NN covariance thresholds. Intermediate rows select task estimates from the pooled-factor and target-only-factor runs.}
\label{tab:nn_threshold_sensitivity}
\begin{tabular*}{\linewidth}{@{\extracolsep{\fill}}lcc@{}}
\toprule
Threshold $\delta_x$ & Tasks using pooled factors & ATE RMSE \\
\midrule
0 & 0/21 & 0.0330 \\
0.006 & 3/21 & 0.0330 \\
0.010 & 12/21 & 0.0327 \\
0.012 & 19/21 & 0.0327 \\
0.013 & 21/21 & 0.0327 \\
1.000 (selected) & 21/21 & 0.0327 \\
\bottomrule
\end{tabular*}
\end{table}

\subsection{PeerRead experiments under temporal and outcome-mechanism shifts}\label{app:peerread}

\paragraph{Data and treatment.}
To test the generalization of TRACE-NN and TRACE-AGENT to an additional corpus and non-LLM-generated outcomes, we adapt PeerRead \citep{kang2018dataset} into an ATE estimation benchmark with distribution shift following the semi-synthetic construction of \citet{veitch2020adapting}. We use titles and abstracts from 11,778 scientific papers in the arXiv cs.AI, cs.CL, and cs.LG collections as covariates. The source contains 9,159 papers submitted before 2017, and the target contains 2,619 papers submitted in 2017. Treatment indicates whether the parsed full paper contains a theorem reference.

\paragraph{Outcome construction.}
Let $Z(x)$ indicate whether the title contains buzzwords, and let $\pi_{\mathrm{ref}}(z)$ denote the corpus-wide treatment proportion among papers with $Z(x)=z$. This reference is fixed across domains. The source outcome mean is $\mu_t^P(x)=\sigma(0.25t+b(x))$, where $\sigma$ is the logistic function and $b(x)=5\{\pi_{\mathrm{ref}}(Z(x))-0.2\}$. We consider two target conditions.
\begin{itemize}
\item \textbf{Temporal shift.} The target retains the source outcome function, $\mu_t^Q(x)=\mu_t^P(x)$. The populations differ through their submission period.
\item \textbf{Temporal plus mechanism shift.} The target uses $\mu_t^Q(x)=\sigma(0.25t+b(x)+E(x)t)$, where $E(x)$ is a fixed rule-based indicator that the abstract reports an empirical evaluation. This increases the treated-arm log-odds by one for those papers and preserves the control-arm mechanism.
\end{itemize}
For each domain $*\in\{P,Q\}$, we sample $Y_i^*\sim\operatorname{Bernoulli}(\mu_{T_i^*}^*(x_i^*))$. The benchmark target ATE is $\tau^Q=(n^Q)^{-1}\sum_{i=1}^{n^Q}\{\mu_1^Q(x_i^Q)-\mu_0^Q(x_i^Q)\}$, which equals 0.0587 under temporal shift and 0.1800 under the additional mechanism shift.

\paragraph{Evaluation.}
We generate five outcome replicates on the fixed temporal split. Papers, treatments, and domain membership remain unchanged across replicates. We report ATE RMSE against the known target effect, with SEs from 5,000 bootstrap resamples of the replicate IDs. Agent estimates use the median of three runs within each replicate; statistical methods use one fit per replicate.

TRACE-AGENT and direct estimation receive the title and abstract as text. TRACE-NN and the original statistical baselines use bag-of-words features. We also evaluate pooled FIDDLE and CausalBERT under target-only and pooled training. CausalBERT receives the text directly and uses the implementation and hyperparameters described in Appendix~\ref{app:additional_baselines}, with a maximum input length of 250 word pieces.

\begin{table}[ht]
\centering
\normalsize
\setlength{\tabcolsep}{3pt}
\renewcommand{\arraystretch}{1.15}
\caption{Target ATE RMSE on PeerRead for TRACE-AGENT and direct LLM estimation. Bootstrap SEs are reported in parentheses.}
\label{tab:peerread_agent}
\begin{tabular*}{\linewidth}{@{\extracolsep{\fill}}lcc@{}}
\toprule
Method & Temporal shift & \makecell{Temporal +\\mechanism shift} \\
\midrule
TRACE-AGENT, DeepSeek-V4-Flash & 0.0271 (0.0082) & 0.0236 (0.0038) \\
Direct estimation, DeepSeek-V4-Flash & 0.0586 (0.0118) & 0.0266 (0.0077) \\
TRACE-AGENT, Qwen3-4B & 0.0401 (0.0055) & 0.0220 (0.0042) \\
Direct estimation, Qwen3-4B & 0.2511 (0.0657) & 0.2368 (0.0366) \\
\bottomrule
\end{tabular*}
\end{table}

As shown in Table~\ref{tab:peerread_agent}, TRACE-AGENT achieves substantially lower RMSE than direct estimation for Qwen3-4B in both conditions and for DeepSeek-V4-Flash under temporal shift. These comparisons extend the evidence for TRACE-AGENT to scientific text, a chronological population split, and analytically generated outcomes.

\begin{table}[H]
\centering
\normalsize
\setlength{\tabcolsep}{3pt}
\renewcommand{\arraystretch}{1.15}
\caption{Target ATE RMSE on PeerRead for statistical methods. Bootstrap SEs are reported in parentheses. Bold indicates the lowest observed RMSE in each condition.}
\label{tab:peerread_statistical}
\begin{tabular*}{\linewidth}{@{\extracolsep{\fill}}lcc@{}}
\toprule
Method & Temporal shift & \makecell{Temporal +\\mechanism shift} \\
\midrule
TRACE-NN & \textbf{0.0155 (0.0031)} & \textbf{0.0206 (0.0065)} \\
$\ell_1$-TCL (TARNet) & 0.0212 (0.0069) & 0.0305 (0.0049) \\
$\ell_1$-TCL (DragonNet) & 0.0249 (0.0052) & 0.0373 (0.0112) \\
FIDDLE (target-only) & 0.0374 (0.0057) & 0.0344 (0.0103) \\
FIDDLE (source-only) & 0.0340 (0.0078) & 0.0414 (0.0088) \\
FIDDLE (pooled) & 0.0376 (0.0058) & 0.0415 (0.0118) \\
Finetune LASSO & 0.0517 (0.0110) & 0.0400 (0.0091) \\
Finetune Vanilla-NN & 0.0535 (0.0069) & 0.0709 (0.0091) \\
CausalBERT (target-only) & 0.0315 (0.0060) & 0.0264 (0.0055) \\
CausalBERT (pooled) & 0.0169 (0.0056) & 0.0278 (0.0064) \\
\bottomrule
\end{tabular*}
\end{table}

Table~\ref{tab:peerread_statistical} shows that TRACE-NN achieves the lowest observed RMSE among the evaluated statistical methods in both conditions. Its improvement over source-only, target-only, and pooled FIDDLE supports the benefit of source-to-target adaptation on this additional corpus.

\subsection{Simulation study}
\label{sec:simulation}
\paragraph{Data generating process.}
Let covariates follow $\boldsymbol{x}^* = \boldsymbol{B}^* \boldsymbol{f}^* + \boldsymbol{u}^*$ for both $* \in \{P, Q\}$ with $r = 4$ factors. We draw factors $\boldsymbol{f}^*$ and idiosyncratic components $\boldsymbol{u}^*$ for both source and target from $\text{Unif}[-1,1]$, and source loadings $\boldsymbol{B}^P = (b_{ij}^P)_{p \times r}$ from $b_{ij}^P \overset{i.i.d.}{\sim} \text{Unif}[-\sqrt{3},\sqrt{3}]$. Target loadings are obtained via perturbation $b_{ij}^Q = b_{ij}^P + \epsilon_{ij}^B$ with $\epsilon_{ij}^B \overset{i.i.d.}{\sim} \mathcal{N}(0, 0.01)$. Given covariates, treatments are drawn as $T_i^* \sim \operatorname{Bernoulli}(\pi^*(\boldsymbol{f}^*_i, \boldsymbol{u}^*_i))$ and outcomes follow $Y_i^* = \mu^*(\boldsymbol{f}_i^*, \boldsymbol{u}_i^*) + T_i^*\Delta^*(\boldsymbol{f}_i^*, \boldsymbol{u}_i^*) + \varepsilon_i^*$ with $\varepsilon_i^* \overset{i.i.d.}{\sim} \mathcal{N}(0, 1/4)$, where $\pi^*$, $\mu^*$, and $\Delta^*$ denote the propensity, baseline outcome, and conditional treatment effect functions given the latent covariates, respectively. The outcome regressions given the observed numerical covariates are
\[
\mu_t^*(\boldsymbol x)
=\EE_*\!\left[\mu^*(\boldsymbol f^*,\boldsymbol u^*)
+t\Delta^*(\boldsymbol f^*,\boldsymbol u^*)
\,\middle|\,\boldsymbol X^*=\boldsymbol x\right],
\qquad t\in\{0,1\}.
\]
We now specify the latent-covariate functions.

Source functions are additive over the factors and $|\mathcal{J}^P| = 5$ idiosyncratic components. The propensity is $\pi^P = \rho \circ \sigma \circ \eta^P$, where $\eta^P(\boldsymbol{f}^P, \boldsymbol{u}^P) = \boldsymbol{\alpha}^\top \boldsymbol{f}^P + \boldsymbol{\phi}^\top \boldsymbol{u}^P_{\mathcal{J}^P}$, $\sigma(x) = (1+e^{-x})^{-1}$ is the sigmoid, and $\rho(a) = 0.8a + 0.1$ projects to $[0.1, 0.9]$ to ensure overlap. The outcome and treatment effect functions are $\mu^P(\boldsymbol{f}^P, \boldsymbol{u}^P) = \boldsymbol{\beta}^\top \boldsymbol{m}(\boldsymbol{f}^P) + \boldsymbol{\psi}^\top \boldsymbol{u}^P_{\mathcal{J}^P}$ and $\Delta^P(\boldsymbol{f}^P, \boldsymbol{u}^P) = \tau_0 + \boldsymbol{\gamma}^\top \boldsymbol{f}^P + \boldsymbol{\omega}^\top \boldsymbol{u}^P_{\mathcal{J}^P}$, with element-wise nonlinearities $\boldsymbol{m}(\cdot)$ in $\mu^P$.

\begin{figure}[p]
    \centering
    \begin{subfigure}{0.65\linewidth}
        \centering
        \includegraphics[width=\linewidth]{\arxivpath 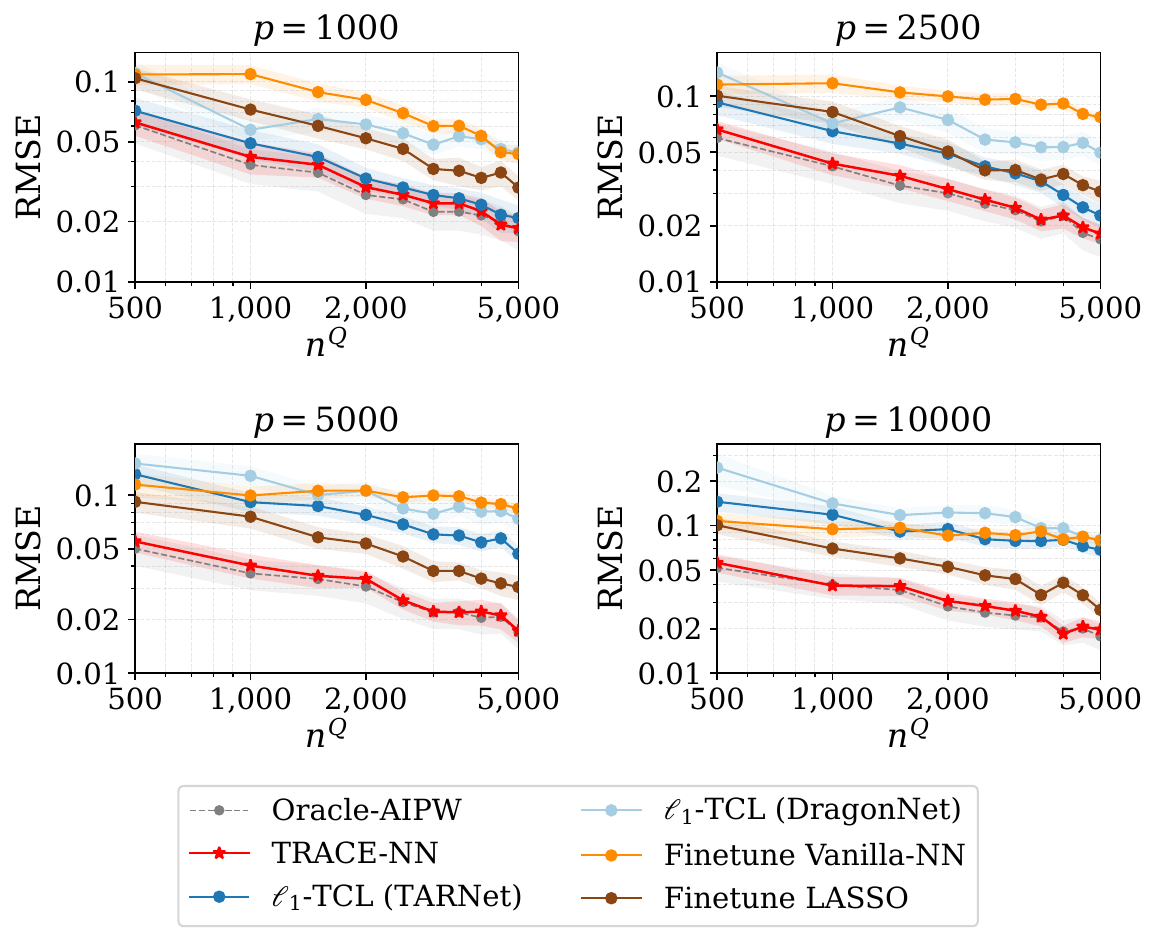}
        \caption{TRACE-NN vs.\ transfer learning baselines.}
        \label{fig:sim_method_compare}
    \end{subfigure}
    \par\medskip
    \begin{subfigure}{0.65\linewidth}
        \centering
        \includegraphics[width=\linewidth]{\arxivpath 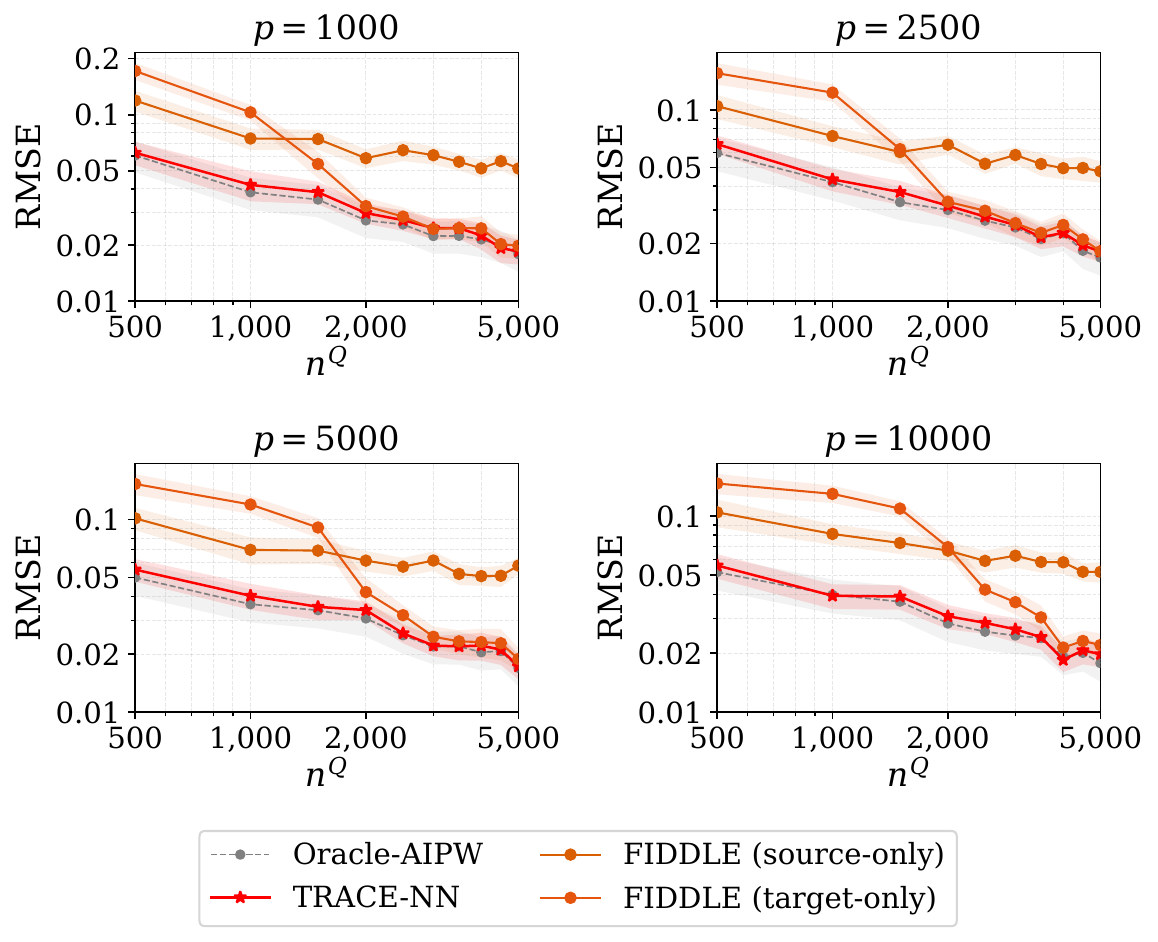}
        \caption{Ablation study with single-domain baselines}
        \label{fig:sim_ablation}
    \end{subfigure}
    \caption{ATE estimation RMSE (log--log scale) across $p \in \{1000, 2500, 5000, 10000\}$ and $n^Q \in [500, 5000]$. \textbf{(a)} TRACE-NN (red) closely tracks Oracle-AIPW (gray, dashed) and uniformly dominates all transfer baselines; the gap widens with $p$. \textbf{(b)} Ablation isolating individual components: FIDDLE (source-only, no target finetuning) and FIDDLE (target-only, no source pretraining). TRACE-NN achieves the best data efficiency, with the largest gains at small $n^Q$ and large $p$.}
    \label{fig:sim_results}
\end{figure}

Target functions are additive perturbations of their source counterparts, with one additional idiosyncratic dependence ($\mathcal{J}^Q = \mathcal{J}^P \cup \{6\}$):
$\eta^Q(\boldsymbol{f}^Q, \boldsymbol{u}^Q) = \eta^P(\boldsymbol{f}^Q, \boldsymbol{u}^Q) + \tilde{\boldsymbol{\alpha}}^\top \boldsymbol{f}^Q$,
$\mu^Q(\boldsymbol{f}^Q, \boldsymbol{u}^Q) = \mu^P(\boldsymbol{f}^Q, \boldsymbol{u}^Q) + \tilde{\boldsymbol{\beta}}^\top \boldsymbol{f}^Q + \tilde{\psi}_1 u_1^Q$,
$\Delta^Q(\boldsymbol{f}^Q, \boldsymbol{u}^Q) = \Delta^P(\boldsymbol{f}^Q, \boldsymbol{u}^Q) + (\tilde{\tau}_0 - \tau_0) + \tilde{\boldsymbol{\gamma}}^\top \boldsymbol{f}^Q + \tilde{\omega}_6 u_6^Q$.
We set $\tau_0 = 3$ and $\tilde{\tau}_0=4$, giving ground-truth target ATE $\tau^Q=\EE_Q[\Delta^Q(\boldsymbol f^Q,\boldsymbol u^Q)]=4$.
We vary $p \in \{1000, 2500, 5000, 10000\}$ and $n^Q \in \{500, 1000, \ldots, 5000\}$ with $n^P = 10{,}000$ fixed, running $100$ replications per configuration. We report RMSE with 95\% confidence bands in Figure~\ref{fig:sim_results}.

\paragraph{Simulation parameter values.}
The structural parameter values used in the data generating process above are as follows. The nonlinear factor map $\boldsymbol{m}$ in the source outcome model is drawn once from the candidate set $\{\mathrm{id}, \sin, \arctan, 2|\cdot|-1\}$, and fixed as
\[
\boldsymbol{m}(\boldsymbol{f}^P) = (\arctan(f^P_1),\, 2|f^P_2|-1,\, 2|f^P_3|-1,\, f^P_4)^\top.
\]
The propensity coefficients are drawn i.i.d. from $\mathrm{Unif}[-0.3,0.3]$, yielding
\[
\boldsymbol{\alpha} = (-0.075,\,0.270,\,0.139,\,0.059)^\top,
\qquad
\boldsymbol{\phi} = (-0.206,\,-0.206,\,-0.265,\,0.220,\,0.061)^\top .
\]
The outcome and treatment effect coefficients are drawn i.i.d. from
$\mathrm{Unif}[-1,1]$, yielding
\begin{align*}
\boldsymbol{\beta}&=(0.416,\,-0.959,\,0.940,\,0.665)^\top,
\qquad
\boldsymbol{\psi}=(-0.575,\,-0.636,\,-0.633,\,-0.392,\,0.050)^\top,\\
\boldsymbol{\gamma}&=
(-0.136,\,-0.418,\,0.224,\,-0.721)^\top,
\quad
\boldsymbol{\omega}=(-0.416,\,-0.267,\,-0.088,\,0.570,\,-0.601)^\top .
\end{align*}
For the target-domain perturbation, we set
\[
\tilde{\boldsymbol{\alpha}}=(0.1,\,-0.1,\,0,\,0)^\top,
\qquad
\tilde{\boldsymbol{\beta}}=(0.5,\,-0.5,\,0,\,0)^\top,
\qquad
\tilde{\boldsymbol{\gamma}}=(0.3,\,0,\,0,\,0)^\top,
\]
with $\tilde{\psi}_1=0.2$ and $\tilde{\omega}_6=-0.1$; the intercepts $\tau_0=3$ and $\tilde{\tau}_0=4$ are given above. All structural coefficients are drawn once and held fixed across replications; only the sampled covariates, treatments, and outcome noise vary.

\paragraph{Results.}
As reported in Figure~\ref{fig:sim_method_compare}, TRACE-NN consistently achieves near-oracle performance across all $(p, n^Q)$ configurations, and the performance gap between TRACE-NN and other transfer baselines widens as the ambient dimension $p$ grows. We attribute this advantage to two design choices. First, the diversified projection matrix extracts factor surrogates from the sample covariance without learnable parameters, yielding stable low-dimensional representations even at large $p$. Second, the two-stage pipeline passes the source model's predictions as an additional input to the target model, serving as implicit dimension reduction: when distribution shift is moderate, the effective number of idiosyncratic components in the finetuning stage is smaller than in the pretraining stage. This avoids imposing explicit constraints on target model weights, so that TRACE-NN's tolerance to distribution and posterior shift is less dependent on hyperparameter tuning.

The ablation in Figure~\ref{fig:sim_ablation} supports the pretraining-finetuning architectural design of TRACE-NN. Without target finetuning, FIDDLE (source-only) cannot account for distribution and posterior shift between domains, leading to persistent bias that does not diminish with increasing $n^Q$. Without source pretraining, FIDDLE (target-only) must learn all functional structures from the small target dataset alone, resulting in high variance in the large-$p$, small-$n^Q$ regime. TRACE-NN combines both stages to mitigate each failure mode.

\clearpage
\subsection{News device preference experiment}\label{sec:news-exp}

We use the semi-synthetic \textit{News} benchmark \citep{johansson2016learning} to validate TRACE-NN on another real-world numerical transfer ATE estimation setting. The benchmark provides $50$ independent datasets, each containing $5{,}000$ news items from the NY Times corpus, where each news item is a $3{,}477$-dimensional bag-of-words count vector. The treatment $T \in \{0,1\}$ indicates the viewing device (desktop or mobile), and the outcome $Y \in \RR$ measures reader experience. Both treatment assignment and outcome generation depend on a $50$-dimensional LDA topic distribution $z(x)$: treatment follows a softmax over the similarity between $z(x)$ and device-specific topic centroids, and the outcome is a linear function of these similarities plus Gaussian noise. This couples confounding to article content. Each dataset is split by total word count: the $4{,}750$ items with the lowest counts form the source domain, and the $250$ items with the highest counts (the upper $5\%$ of the word-count distribution) form the target domain.

\paragraph{Results.}
Table~\ref{tab:news_results} summarizes performance on the \textit{News} benchmark, averaged over the $50$ datasets. TRACE-NN achieves the lowest RMSE, outperforming all transfer baselines by a clear margin. FIDDLE (target-only) and FIDDLE (source-only) each perform substantially worse, confirming that source pretraining combined with target finetuning is essential for the transfer gain.

\begin{table}[t]
\centering
\small
\setlength{\tabcolsep}{1.5pt}
\renewcommand{\arraystretch}{1.08}
\newcommand{\se}[1]{\,{\scriptsize(#1)}}
\caption{Target-domain ATE estimation RMSE on the News Device Preference benchmark across 50 datasets ($n=5{,}000$, $p=3{,}477$; lower is better). Standard errors are in parentheses.}
\label{tab:news_results}
\begin{tabular*}{\linewidth}{@{\extracolsep{\fill}}ccccccc@{}}
\toprule
\makecell{$\ell_1$-TCL\\(DragonNet)}
& \makecell{$\ell_1$-TCL\\(TARNet)}
& \makecell{Finetune\\LASSO}
& \makecell{Finetune\\Vanilla-NN}
& \makecell{FIDDLE\\(source-only)}
& \makecell{FIDDLE\\(target-only)}
& \makecell{\textbf{TRACE-NN}\\\textbf{(ours)}} \\
\midrule
0.6075\se{0.0751} & 0.3518\se{0.0424} & 0.2381\se{0.0205} & 0.3107\se{0.0348} & 0.8785\se{0.1458} & 0.3030\se{0.0315} & \textbf{0.2278}\se{0.0218} \\
\addlinespace[2pt]
\bottomrule
\end{tabular*}
\end{table}

\end{document}